\documentclass[journal]{IEEEtran}
\usepackage{amsfonts} 
\usepackage[caption=false,font=normalsize,labelfont=sf,textfont=sf]{subfig}
\usepackage{float} 
\usepackage{cite}
\usepackage{amsmath}
\usepackage{graphicx}
\graphicspath{{../pdf/}{../jpeg/}}
\DeclareGraphicsExtensions{.pdf,.jpeg,.png}
\usepackage{array}
\usepackage{url}
\usepackage{algorithm}
\usepackage{algpseudocode}
\usepackage{algorithmicx}
\usepackage{booktabs}
\usepackage{multirow}
\usepackage{pifont}
\usepackage{algpseudocode}
\usepackage{tabularx}

\begin{document}

\title{OOD-Aware Joint Prediction and Planning for Autonomous Driving with Contrastive Learning and Reconstruction-Based Filtering}
\author{\IEEEauthorblockN{Yiran Zhang,
Hui Shi,
Shanhe Lou,
Chen Lv\IEEEauthorrefmark{1}}
        
\thanks{School of Mechanical and Aerospace Engineering, Nanyang Technological University, 639798 Singapore. 
Corresponding author: Chen Lv (email: lyuchen@ntu.edu.sg).}}

\IEEEtitleabstractindextext{%
\begin{abstract}
Data-driven approaches demonstrate significant potential in comprehending complex traffic scenarios and endowing driving with advanced intelligence. However, deploying agents trained exclusively on clean datasets, without sufficient exposure to critical or hazardous situations, poses significant safety risks. Collecting balanced, diverse, and safety-critical data remains prohibitively expensive in practice. Furthermore, learning-based models often struggle with out-of-distribution scenarios, leading to overconfident and unreliable predictions despite extensive training. To address these challenges, we propose a prediction and planning framework that uses Stackelberg-inspired sequential optimization and diffusion models to generate counterfactual samples. The encoder is trained on both positive and generated counterfactual samples, while the decoder is trained to reconstruct the anchors from the real dataset. During inference, joint prediction-and-planning candidates are filtered using their contrastive similarity scores and reconstruction errors, and a contingency plan is used when no candidate satisfies the filtering criteria. We trained our agent using the Argoverse 2 dataset and evaluated its performance across diverse datasets, including the Argoverse 2 test set, HighD, RounD, NGSIM, and NuScenes, under log replay, cooperative, hybrid cooperative, and adversarial environments in a closed-loop fashion. The best-performing variant achieves an overall successful-accomplishment rate of 85.3\% in the aggregated evaluation results. A limitation of the current contingency mechanism is that it may respond conservatively to OOD cases and cause unnecessary stops.
\end{abstract}
}

\maketitle
\IEEEdisplaynontitleabstractindextext
\IEEEpeerreviewmaketitle

\section{Introduction}
\begin{figure}
    \centering
    \includegraphics[width=0.8\linewidth]{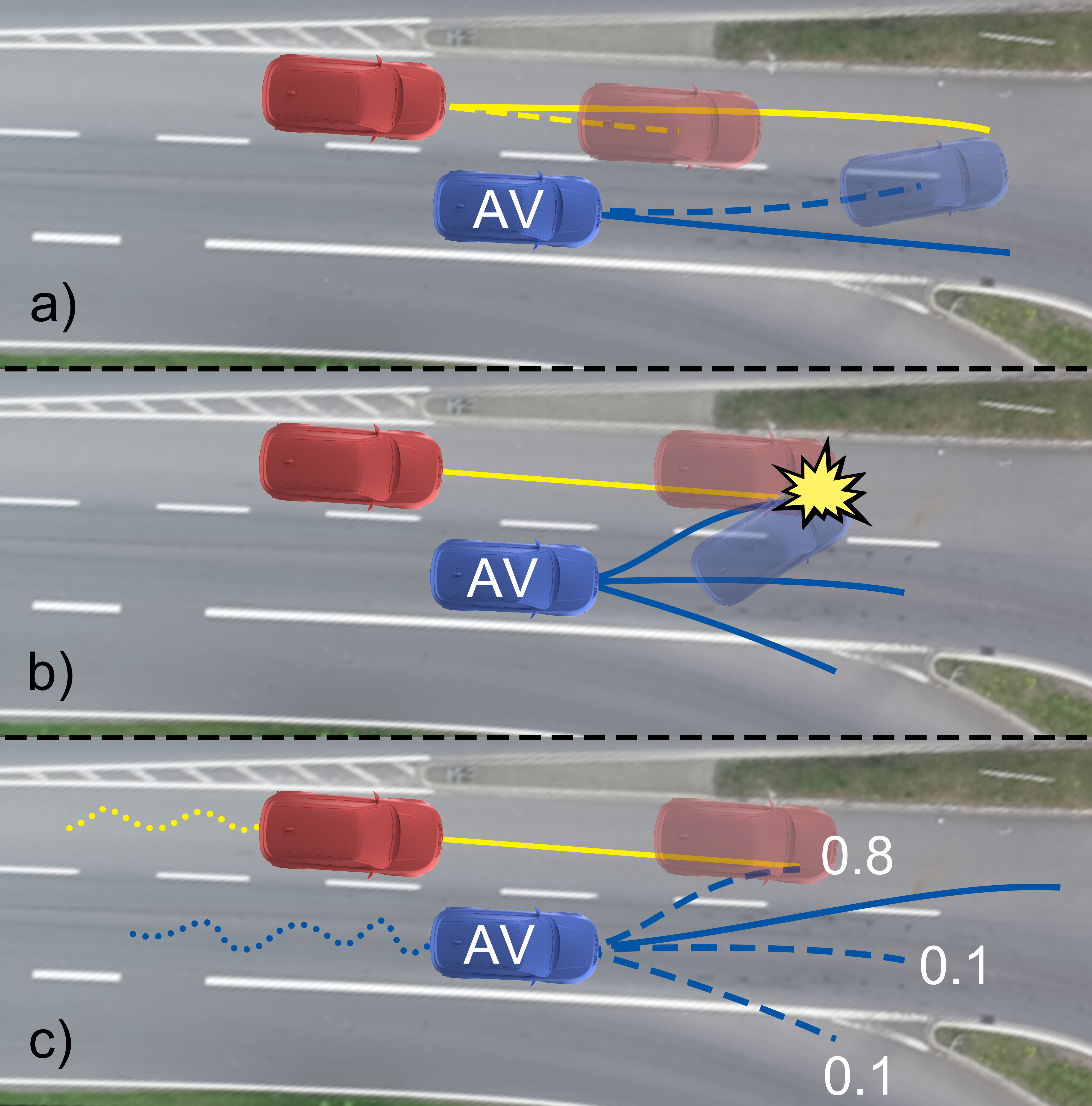}
    \caption{Problems in prediction and planning for autonomous driving (background image from \cite{rounDdataset}).}
    \label{probintro}
\end{figure}

\IEEEPARstart{T}{he} intrinsic uncertainties in traffic scenarios naturally guide autonomous driving research toward data-driven approaches. Recent advancements in learning-based methodologies have significantly raised the upper bound of autonomous driving capabilities, paving the way toward intelligent, human-like future mobility \cite{chen2024end}. On the other hand, learning-based approaches often exhibit significant lower-bound performance, as existing supervised methods are typically trained on datasets consisting exclusively of positive samples from normal driving scenarios \cite{liu2021social}. Consequently, these models cannot accurately assess the consequences of ego-vehicle actions and, furthermore, lack the capability to effectively handle out-of-distribution contexts \cite{saadatnejad2022socially, sun2024causalagents}. Several challenges in prediction and planning for autonomous driving (EV) are summarized in Figure \ref{probintro}.

As illustrated in Figure \ref{probintro} a), the planned trajectory of the EV significantly influences the future movements of surrounding traffic participants (STPs), causing substantial deviations from the ground-truth trajectory (solid yellow line), even when the traffic scenario closely resembles those in the training dataset. This mutual influence necessitates considering the interdependence between prediction and planning, while accounting for aleatoric uncertainty. From this viewpoint, prediction and planning involve more than simply minimizing average displacement error \cite{weng2023joint}.

Consequently, recent studies have introduced joint prediction-and-planning frameworks \cite{zheng2024genad} or conditional prediction methods \cite{khandelwal2020if,song2020pip}. As shown in Figure \ref{probintro} b), these approaches aim to eliminate plan–prediction pairs that may lead to collisions with STPs and select the pair with the lowest risk, effectively requiring the predictor to forecast potential collisions accurately. However, since collision scenarios are rarely present in the predictor’s training dataset, the reliability of these integrated prediction-and-planning frameworks remains questionable. 

From a safety perspective, it is preferable to generate multimodal future forecasts \cite{gupta2018social}, or at least provide multiple candidate plans. In practice, various methods exist for handling multiple planning candidates, for instance, using learning-based algorithms or hand-crafted metrics to score each candidate plan \cite{cheng2024pluto}, which is either from a predefined dictionary or through a neural network, as illustrated in Figure \ref{probintro} c). To further enhance safety, feasible future plans can be refined using techniques such as Model Predictive Control (MPC) filtering, ensuring they do not collide with predicted STP movements and remain dynamically feasible, as shown by the solid blue line in Figure \ref{probintro} c). However, these methods typically assume that the input to the predictor is in-distribution, which is not always the case in  real-world, open-world scenarios \cite{kong2021opengan}. When the context input is out-of-distribution, none of the aforementioned techniques can guarantee the reliability of the resulting plans.

Inspired by contrastive learning \cite{liu2021social} and reconstruction-based OOD detection \cite{graham2023denoising}, we apply these techniques to the coupled joint prediction-and-planning problem. The novelty does not lie in contrastive or reconstruction-based learning individually. Instead, we generate counterfactual joint PnP samples for contrastive representation learning and use reconstruction error to assess whether candidate PnP combinations are well represented by the anchor training distribution. During inference, the contrastive similarity score and reconstruction error are jointly used to filter PnP candidates. Our approach is designed to ensure that a NN-based planner can distinguish between "good" and "bad" plans, while also being aware of its limitations stemming from training data. In contrast to prior works such as \cite{liu2021social} and \cite{cheng2024pluto}, our method introduces a more deliberate strategy for generating negative samples based on STP interaction analysis. Unlike NN scoring or hand-crafted metric-based planners \cite{li2024hydra}, our framework jointly leverages contrastive and reconstruction losses to guide both prediction and planning, explicitly accounting for limitations of the training distribution. Following the "wooden barrel theory," we argue that system performance is constrained not by its upper bound, but by its weakest points. To identify this lower bound, we conduct rigorous cross-dataset evaluations under diverse STP behavior settings, including adversarial attacks \cite{ding2023survey}. Compared to representative baselines, our method achieves improved aggregated successful-accomplishment rates. Our key contributions are as follows:
\begin{itemize}
    \item We formulate an AV–STP interaction model and define "bad" plans and predictions. Based on this formulation, we employ Stackelberg-inspired sequential optimization and diffusion models to generate counterfactual samples for planner training.
    \item We design a novel NN-based planner where the encoder is trained using contrastive loss with both positive and negative samples, while the decoder is trained to reconstruct the anchors. During inference, contrastive and reconstruction losses are used to evaluate plan–prediction candidates generated by a static and a dynamic dictionary.
    \item We train our model exclusively on the Argoverse 2 dataset and evaluate it across diverse environments, including the Argoverse 2 test set, NGSIM, HighD, RounD, and NuScenes, under log-replay, cooperative, hybrid-cooperative, and adversarial STP behaviors. 
\end{itemize}

\section{Related Work}
\subsection{Interaction-aware Prediction and Planning}
Trajectory prediction and planning (PnP) are essential for mobile platforms, enabling safe and efficient navigation in dynamic environments. This is particularly important for high-speed platforms such as autonomous vehicles. However, predicting future states is inherently uncertain, and the future motions of surrounding agents are influenced by the planned actions of the autonomous vehicle itself. To simplify the problem, certain assumptions are introduced. In general, these assumptions fall into three primary categories.

Interactive participants can be assumed to behave rationally, similar to playing chess, where each agent selects the optimal response \cite{liu2024game, hang2023brain}. This assumption offers a key advantage: it enables direct and dedicated estimation of traffic participants' responses\cite{hang2020human}. However, the drawback of this approach is equally significant. The assumption of universal rationality is often unrealistic for diverse traffic participants, necessitating additional effort to identify individual driving styles \cite{wang2020driver, hang2020human, zhang2022human}. Game-theoretic methods are therefore more suitable in contexts involving connected vehicles \cite{liu2024game}, which represent a future mobility scenario where all agents possess sufficient intelligence to anticipate the behaviors of others and respond optimally. In such a setting, vehicles can travel with minimal spacing to maximize road utilization, while maintaining collision avoidance.

In mixed-traffic environments involving both autonomous vehicles and human drivers, the consistency assumption is often more suitable than game-theoretic approaches. To this end, mainstream research has increasingly adopted learning-based methods \cite{sun2023modality, huang2022survey, huang2025vision}. For consistent future motion forecasting, historical trajectories are encoded using a variety of neural architectures, including recurrent networks such as LSTM \cite{zhang2024human, marchetti2024smemo}, attention-based mechanisms \cite{chen2022vehicle, zhou2024behaviorgpt}, graph neural networks \cite{jia2023hdgt, li2021hierarchical, guo2024hhgnn, mo2022multi}, graph convolutional networks \cite{bae2023set, lu2022vehicle}, and graph attention networks \cite{chen2022vehicle}. These models often incorporate additional context such as high-definition maps \cite{gao2020vectornet, tolstaya2021identifying} or memory modules \cite{marchetti2020multiple, zhang2024interactive, hao2023improving} to enable closed loop corrections. However, a uni-modal prediction of future motion that ignores the influence of the autonomous agent can lead to unsafe, inefficient, and interaction-unaware planning.

To explicitly account for the autonomous vehicle’s impact, recent research has proposed conditional prediction frameworks \cite{khandelwal2020if, song2020pip, li2019conditional} and joint prediction and planning methods \cite{zheng2024genad, weng2023joint}. These approaches generate predictions and plans simultaneously in a multi-modal fashion. Final PnP pairs are typically selected using hand-crafted criteria, such as collision likelihood or risk metrics. This approach implicitly assumes that neural networks are capable of evaluating and rejecting infeasible combinations by forecasting potential risks or collisions. A major limitation of this assumption is that collision events are extremely rare in standard datasets. Consequently, it is unclear whether models trained on such data can reliably detect unsafe outcomes. In response, contrastive learning methods \cite{liu2021social, chen2021personalized, wang2023fend, cheng2024pluto} have been proposed to augment training data and improve the robustness of both prediction and planning \cite{duan2023causal}. While effective in increasing resilience, these methods do not address the fundamental coupling between prediction and planning. In this context, the generation of negative samples must be approached more deliberately and strategically. Even among end-to-end systems \cite{zheng2024genad}, most are trained on ordinary driving datasets that lack examples of collisions or infeasible PnP outcomes. This raises a critical question: can we trust an algorithm that neither encountered nor learned from failures during training?

To enable learning from failures and estimating the impact of autonomous driving decisions, the algorithm can be trained within a virtual environment, with the assumption that learned behaviors will transfer effectively to real-world scenarios \cite{cao2023continuous, kiran2021deep}. However, reinforcement learning approaches \cite{prudencio2023survey, he2024toward} face an inherent dilemma concerning interaction realism. If the simulated surrounding agents display sufficiently intelligent and humanlike behavior, it raises the question of why their behavior generation algorithms are not used directly for autonomous driving. Conversely, if the simulated agents do not accurately represent realistic traffic scenes, transferring learned dynamics to real-world environments becomes challenging. Offline reinforcement learning \cite{prudencio2023survey} presents a viable alternative but may induce overly aggressive driving behaviors if the reward functions are inadequately designed and can suffer from distribution shifts. 

However, the assumptions described above may not always hold true, particularly in OOD scenarios. A robust PnP framework must explicitly recognize these limitations, as they directly impact the safety and reliability of autonomous driving systems. To address this, we propose a novel PnP scheme that explicitly acknowledges its own limitations.

\subsection{Out-of-distribution Detection}
Machine learning models are notoriously overconfident when confronted with unfamiliar or unknown scenarios, posing significant challenges in safety-critical applications, including but not limited to autonomous driving. To improve safety and robustness, a wide range of OOD detection methods have been developed \cite{yang2024generalized}, including classification-based \cite{liu2020energy}, distance-based \cite{sun2022out}, density-based \cite{nalisnick2018deep}, and reconstruction-based approaches \cite{oza2019c2ae, yang2022out, jiang2023read}. In the context of autonomous driving, most research has focused on perception-related tasks \cite{wu2023meta, wong2020identifying, chen2020robust, balasubramanian2021open, shoeb2024have}, with particular attention to determining whether the sensory input is ID or OOD \cite{wang2025application}.

In contrast, OOD detection in PnP has not been sufficiently explored. Recent studies have begun to question the reliability and robustness \cite{saadatnejad2022socially} of existing PnP schemes by removing causal agents \cite{sun2024causalagents, duan2023causal} or generating adversarial attacks \cite{cao2022advdo, deng2021deep, zhang2024uniada, cao2023robust}. Different from prior adversarial driving methods that generate challenging traffic scenarios for policy training or evaluation, our method generates counterfactual joint PnP pairs offline for representation learning. During inference, the learned representation and reconstruction error are then used to filter PnP candidates. Regarding PnP, there are unique challenges beyond detecting OOD in traffic scene contexts, such as handling current and historical information effectively.

First, due to the coupled relationship between prediction and planning, resulting from the autonomous driving algorithm’s influence on surrounding agents, we expect the PnP module to accurately forecast collisions if a planned trajectory is infeasible. However, most self-driving datasets contain few or no collision events, making it difficult for neural networks to learn to predict such failures. Although prediction and planning are tightly coupled, approaches that perform direct search for the optimal plan (e.g., conditional prediction) implicitly assume that the candidate plans are ID during searching, which is difficult to guarantee in practice. For instance, if a conditional or joint prediction method \cite{weng2023joint} generates two candidate plans with corresponding responses, the selection of one over the other may be based on potential collisions \cite{li2024hydra}. This implicitly assumes that the model has correctly learned to predict collisions, an assumption that is questionable given the lack of such examples in training data.

Moreover, to ensure traffic-rule compliance and support high-level personalization, such as maintaining a preferred speed or desired gap with a lead vehicle, the algorithm must be capable of generating specific plans that may significantly deviate from the ground truth trajectories seen in the dataset \cite{eraqi2022dynamic}. In such cases, while the surrounding traffic context may be ID, the preferred plan itself is OOD. Although certain techniques can be used to condition the model to produce specific plans, the resulting responses of surrounding agents are neither guaranteed during training nor predictable at inference \cite{codevilla2018end}. This requirement also highlights that PnP extends beyond minimizing average displacement error. 

With respect to practical solutions for OOD-aware PnP, one of the most conservative approaches is to ensure that the autonomous vehicle never enters the reachable area of other traffic participants. While this guarantees a high degree of safety, it may lead to overly cautious behavior and can be further balanced by considering legal and ethical constraints \cite{geisslinger2023ethical}. A more strategic alternative involves estimating the limitations of prediction models using failure-aware techniques \cite{yang2023prediction}, which aim to account for the inherent limitations of neural networks. Uncertainty quantification methods, such as Bayesian approaches \cite{loquercio2020general, gal2016dropout} or auxiliary error estimation modules \cite{shao2023self, wiederer2023joint, stoler2024safeshift}, can also be employed. However, most of these methods do not explicitly account for the impact of the ego vehicle on the environment.

To address these limitations, we propose a hybrid contrastive and reconstruction-based PnP framework. The contrastive component \cite{liu2021social} enhances the model’s exposure to negative samples. Unlike prior work \cite{liu2021social, cheng2024pluto}, we generate counterfactual joint PnP samples using Stackelberg-inspired sequential optimization and diffusion models, and use them specifically to learn representations of undesirable PnP combinations. The reconstruction component \cite{zhou2022rethinking, akccay2019skip} is trained only on anchor samples, enabling it to assess whether history-conditioned joint PnP candidates are well represented by the anchor training distribution. During inference, the contrastive similarity score and reconstruction error are jointly used to filter candidate PnP combinations. This dual mechanism makes the proposed PnP framework aware of distributional deviations in general while being specifically cautious about PnP candidates represented by the generated negative samples.

\section{Methodology}
In this section, we first construct the interaction model for multi-agent systems to further clarify the problem in prediction and planning. Based on this model, we introduce both game-theoretic and diffusion-based methods for generating negative samples to enhance training. Finally, we formally describe the proposed dataset-limitation-aware PnP framework.
\subsection{Interaction Model for PnP}
\begin{figure}[ht]
    \centering
    \includegraphics[width=0.65\linewidth]{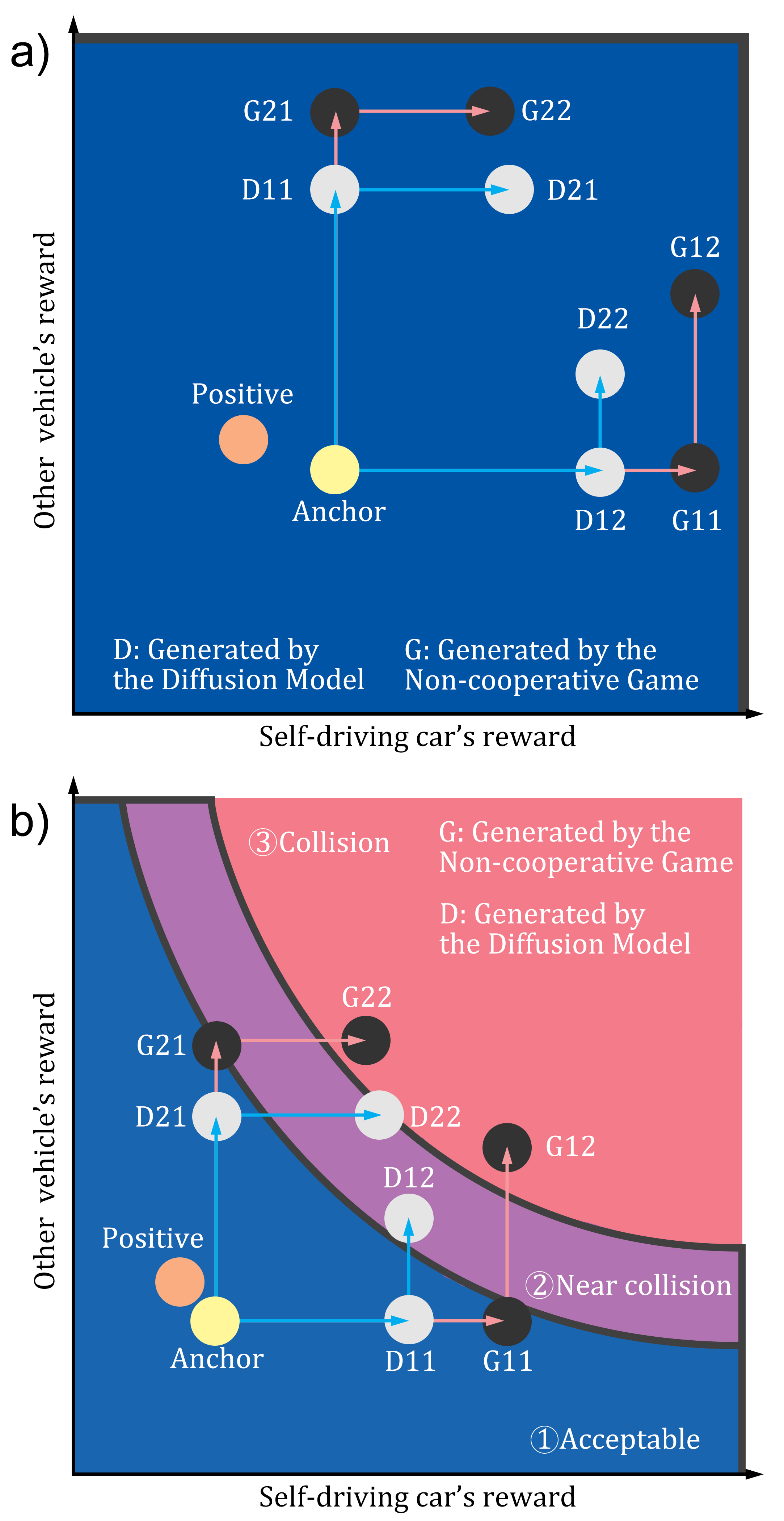}
    \caption{Multi-agent interaction model. a) Interaction-free; b) With interaction}
    \label{interactionmodel}
\end{figure}

For clarity, the multi-agent interaction is simplified to a two-agent scenario, as illustrated in Figure \ref{interactionmodel}. The x-axis and y-axis represent the rewards of the self-driving car and the other agent, respectively, each sorted from low to high. For scenarios involving more than two agents, the number of axes can be extended accordingly.

In the absence of interaction, as shown in Figure \ref{interactionmodel} a), both the self-driving car and the other agent can independently achieve their highest possible reward, that is, the top and right boundaries of the chart, without concern for the other agent’s behaviors. In real-world datasets, such scenarios may appear as scattered data points, labeled "Anchor." These samples may not always be on the boundary as drivers do not always optimize their own rewards, possibly due to personalization, distraction, or fatigue.

When interaction exists, as illustrated in Figure \ref{interactionmodel} b), physical constraints, traffic rules, and ethical considerations prevent both agents from simultaneously achieving their maximum rewards. For example, in a lane change scenario, if the self-driving car accelerates to gain speed, nearby agents may need to slow down and cancel lane-change, and the reverse is also true. In such interactive scenarios, feasible outcomes may lie near a trade-off boundary, where improving one agent's objective can reduce the achievable outcome of the other agent. This conceptual boundary motivates the generation of interaction-conflict counterfactual samples. These points represent an idealized form of future mobility, where all agents can accurately predict each other's intentions and respond precisely. In theory, this would allow vehicles to operate in a bumper to bumper and mirror to mirror manner, maximizing road efficiency without causing collisions.

This conceptual boundary is not intended as a formal equilibrium characterization of mixed traffic. Instead, it is used to motivate the generation of interaction-conflict counterfactual samples. Operating near such a boundary may raise ethical concerns. Beyond this boundary lies a red region representing ethically improper, physically infeasible, or collision-prone interactions, where both agents attempt to maximize their rewards at the same time. Most existing datasets contain samples primarily in the blue region of Figure \ref{interactionmodel}, where interactions are safe and compliant. This imbalance limits the ability of the PnP model to recognize poor prediction and planning combinations, reducing the overall reliability of the system \cite{liu2021social}. This interaction model allows us to produce counterfactual behaviors of both the self-driving agents and the surrounding traffic participants more strategically and deliberately, different from random sampling, social sampling strategy \cite{liu2021social}, context dropouts \cite{cheng2024pluto}, and unstable black-box approaches \cite{kong2021opengan}. 

\subsection{Counterfactual Scene Generation}
Since the near collision boundary in Figure \ref{interactionmodel} can be estimated using game theory, we first construct negative samples inspired by the Stackelberg Game formulation. However, solving such games typically requires access to a white-box vehicle model and an MPC framework \cite{hang2023brain}, which often results in PnP outputs that appear overly structured or robotic. If game theory alone is used, the PnP module may incorrectly interpret negative samples as simply robotic behavior rather than undesirable or unsafe interactions.

To address this, we incorporate a diffusion model to generate more natural and more diverse negative samples, which is commonly used for OOD detection \cite{graham2023denoising, du2023dream}. To generate negative samples, we adopt two complementary approaches. We first construct interaction-conflict counterfactual samples using a sequential optimization strategy inspired by the leader–follower structure of a Stackelberg game. We further incorporate a diffusion model to generate more diverse and human-like counterfactual samples. The sequential optimization encourages stronger interaction conflicts, while the diffusion model introduces diversity and behavioral realism.

\subsubsection{Stackelberg-inspired sequential approach}
The counterfactual generation procedure is inspired by the leader--follower structure of a Stackelberg game. Given an Anchor future trajectory of the autonomous vehicle (EV) $f^{EV,t}_{anc} = \{c_{t+1}, c_{t+2}, \dots, c_{t+N_p}\}$ where $c_{t} = [x_{t}, y_{t}]$ are the cartesian coordinates, from the real dataset, negative sample $G21$ is first produced using Equation (\ref{G21}).
\begin{equation}
    \begin{aligned}
        a^{*, g21} = & \arg\max_{a^{g21}} \sum_{t} \exp (-||f^{EV, t}_{anc} - f^{t}_{v}(s, a^{g21})||^2_2) \\
        s.t. \quad & a_{min} \leq a^{g21} \leq a_{max}
    \end{aligned}
    \label{G21}
\end{equation}
Here, $N_{p}$ denotes the time horizon. $f_{v}$ is the vehicle model that produces a trajectory sequence \cite{sankar2020adaptive}. $s$ refers to the current state of that specific agent. $a_{min}$ and $a_{max}$ are the minimum and maximum control constraints, respectively, including both steering and acceleration. In Equation (\ref{G21}), the explicit form of the reward is not constructed analytically; instead, the formulation emphasizes that the optimal reward might correspond to blocking the future plan of the EV for any reason. $exp$ is introduced to suppress unnecessary blocking behavior when other agents are sufficiently distant and thus incapable of interfering with the EV’s future trajectory. Counterfactual instance $G21$ contains $\{f^{EV}_{anc}, f_{v}(s, a^{*, g21})\}$. For $G22$ containing $\{f^{t}_{v}(s, a^{*, g21}), f^{t}_{v}(s, a^{*, g22})\}$, solution in Equation \ref{G22} is used. 
\begin{equation}
    \begin{aligned}
        a^{*, g22} = & \arg\max_{a^{g22}} \sum_{t} \exp (-||f^{t}_{v}(s, a^{*,g21}) - f^{t}_{v}(s, a^{g22})||^2_2) \\
        s.t. \quad & a_{min} \leq a^{g22} \leq a_{max}
    \end{aligned}
    \label{G22}
\end{equation}
Similarly, counterfactual instances $G11 = \{f^{SV}_{anc}, f_{v}(s, a^{*, g11})\}$ and $G12 = \{f_{v}(s, a^{*, g11}), f_{v}(s, a^{*, g12})\}$ in Figure \ref{interactionmodel} can be constructed. $f^{SV}_{anc}$ is the anchor trajectory of the surrounding road users (SV). 

\subsubsection{Diffusion model approach}
To produce counterfactual samples using a diffusion approach, the input to the neural network must first be decoupled from interaction, meaning that the produced outputs should have no connection to the other agents, allowing to produce critical and infeasible prediction and planning. This can be simply achieved through taking only the history trajectory of that specific agent for future generation. For any agents, including both EV and SV, in the traffic scene, $K$ candidate plans/predictions are generated via the diffusion model $f^{k}_{d}(h)$. The related method can be found in \cite{jiang2023motiondiffuser, zhong2023guided}. The major difference is that only single history trajectory $h$ is used for each agent, and the goal-conditioned form is not used to improve searching efficiency, because the Stackelberg-inspired sequential approach already provides interaction-conflict counterfactual samples based on the vehicle dynamics. For $D21 = \{f^{EV}_{anc}, f^{k^{*}_{21}}_{d}(h)\}$, $f^{k^{*}_{21}}_{d}(h)$ can be simply found by Equation (\ref{D21}).
\begin{equation}
    k^{*}_{21} =  \arg\max_{k_{21}} \sum_{t} \exp (-||f^{EV,t}_{anc} - f^{k_{21},t}_{d}(h)||^2_2)
    \label{D21}
\end{equation}
$D22 = \{f^{k^{*}_{21}}_{d}(h), f^{k^{*}_{22}}_{d}(h)\}$ can be solved by Equation (\ref{D22}). 
\begin{equation}
    k^{*}_{22} =  \arg\max_{k_{22}} \sum_{t} \exp (-||f^{k^{*}_{21}, t}_{d}(h) - f^{k_{22}, t}_{d}(h)||^2_2)
    \label{D22}
\end{equation}
Similarly, $D11 = \{f^{SV}_{anc}, f^{k^{*}_{11}}_{d}(h)\}$ and $D12 = \{f^{k^{*}_{11}}_{d}(h), f^{k^{*}_{12}}_{d}(h)\}$ can be obtained. 

The sequential procedure can be extended through additional leader--follower updates to generate more counterfactual samples. In this work, only one sequential update step is used. In this work, we generate eight negative samples, formally denoted as $\{f_{D11}, f_{D12}, f_{D21}, f_{D22}, f_{G11}, f_{G12}, f_{G21}, f_{G22}\}$ for training. More negative samples can be produced using the same framework, and additional criteria can be introduced to select meaningful counterfactual examples.
\begin{figure*}[ht]
    \centering
    \includegraphics[width=0.7\linewidth]{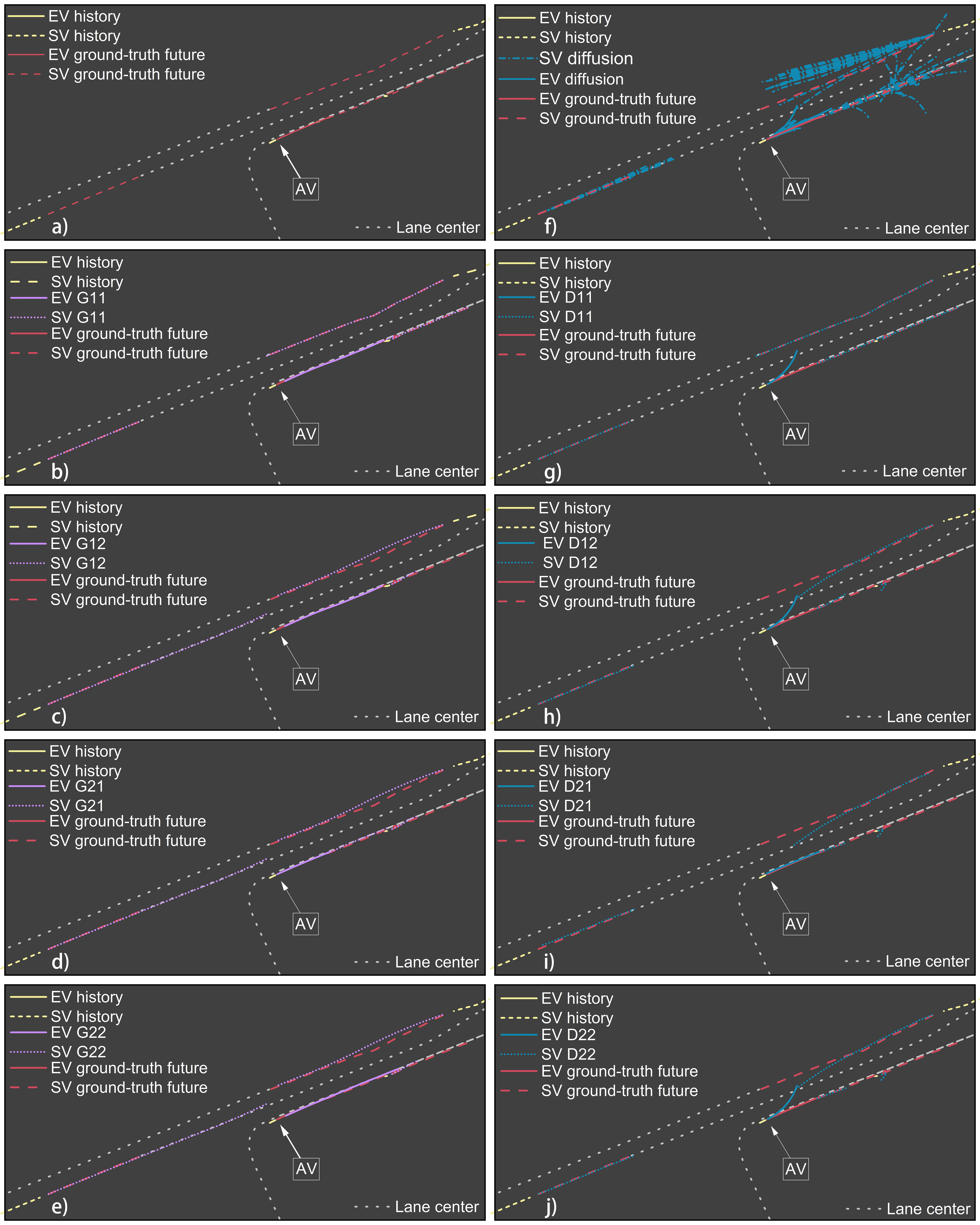}
    \caption{Illustration of the counterfactual samples generated by the game theoretical approach and the diffusion model.}
    \label{Demo}
\end{figure*}
One counterfactual sample is visualized in Figure \ref{Demo}. Figure \ref{Demo} a) shows the ground truth trajectories of all agents from the Argoverse 2 dataset \cite{Argoverse2}. Figure \ref{Demo} f) is the candidate samples produced by the diffusion model. Figure \ref{Demo} b), Figure \ref{Demo} c), Figure \ref{Demo} d), and Figure \ref{Demo} e) represent the four negative samples of the Stackelberg-inspired sequential optimization, where the trend is that the leading vehicle slows down and the self-driving car accelerates, resulting in a rear-end collision. Figure \ref{Demo} g), Figure \ref{Demo} h), Figure \ref{Demo} i), and Figure \ref{Demo} j) showcase another type of negative sample generated by the diffusion model, where the trend is that both the self-driving vehicle and a surrounding vehicle cross the lane boundary and collide. These eight counterfactual samples are treated as negative samples for representation learning. As for the positive samples in Figure \ref{interactionmodel}, we simply apply noise to the anchor, but more sophisticated approaches, such as cooperative-game-based augmentation, could also be used.

\subsection{Predicting and Planning Using Contrastive and Reconstruction Loss}
\begin{figure*}
    \centering
    \includegraphics[width=\linewidth]{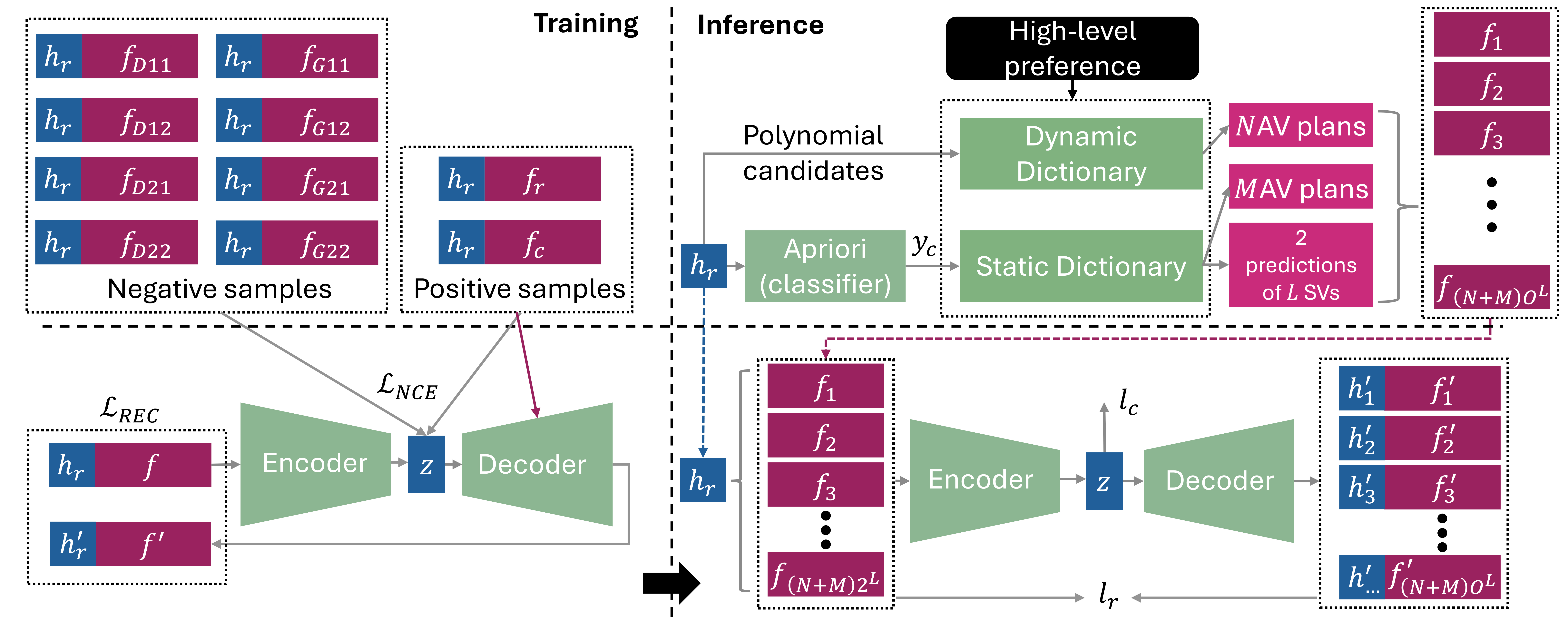}
    \caption{Dataset-limitation-aware PnP framework.}
    \label{frameworkPnP}
\end{figure*}

The PnP framework is illustrated in Figure \ref{frameworkPnP}. 
\subsubsection{Training}
\begin{figure}
    \centering
    \includegraphics[width=0.75\linewidth]{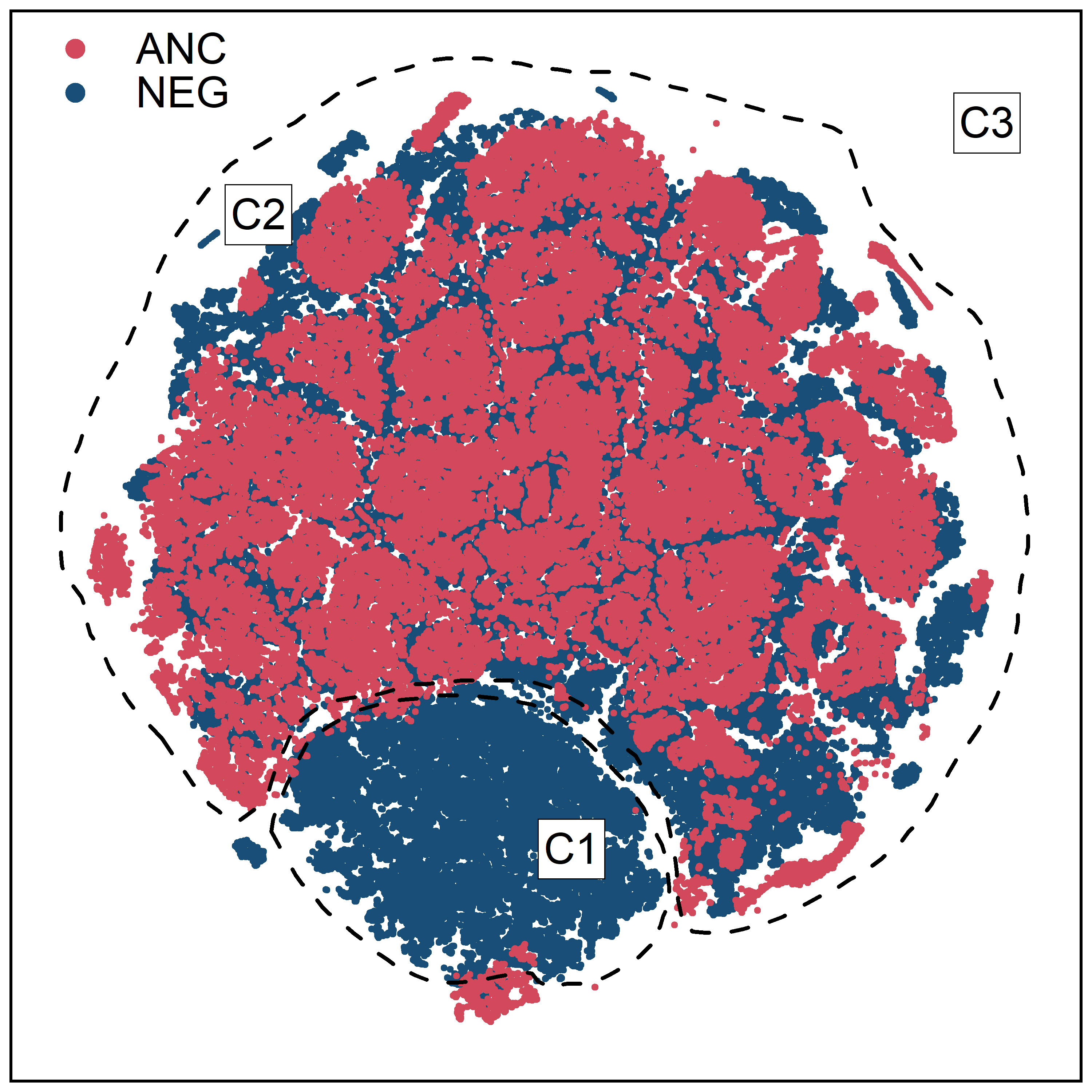}
    \caption{tSNE of the positive and negative encoding. Top layer of the figure: ANC (from anchors); Bottom layer of the figure: NEG (from negative samples).}
    \label{contrastIll}
\end{figure}

As in Figure \ref{frameworkPnP}, the encoder of the PnP module is trained using loss in Equation (\ref{nce}), taking both history trajectory $h_{t} = \{c_{t-N_{h}+1}, c_{t-N_{h}+2}, \dots, c_{t}\}$ and future PnP $f = \{c_{t+1}, c_{t+2}, \dots, c_{t+N_{f}}\}$ as input. $c_{t} = \{x_{t}, y_{t}, d_{t}\}$ contains the cartesian coordinates $(x_{t}, y_{t})$ as well as lateral deviation $d_{t}$ in the Frenet coordinates \cite{werling2010optimal} of all agents to implicitly encode the map information. 
\begin{equation}
    \mathcal{L}_{con} = -\log \frac{\exp (sim(q, k^{+})/\tau)}{\sum^{8}_{n=1} \exp(sim(q, k^{-}_{n})/\tau)},
    \label{nce}
\end{equation}
The embedding $q$ is encouraged to draw closer to the positive embedding $k^{+}$ and be pushed away from the eight generated negative embeddings $k^{-}_{n}$ from $\{f_{D11}, f_{D12}, f_{D21}, f_{D22}, f_{G11}, f_{G12}, f_{G21}, f_{G22}\}$. The positive term is excluded from the denominator to maintain separation pressure between the positive and negative representations, while the log-sum-exp aggregation places greater emphasis on highly similar negative samples. $\tau$ is a temperature hyperparameter, and $sim(u,v)=u^{T}v/(||u||||v||)$ computes the cosine similarity between two vectors. The contrastive loss aims to train the encoder to distinguish positive PnPs from infeasible solutions. Ideally, the encoder should increase the separation between negative and positive samples in the feature space, but Figure \ref{contrastIll} shows what is obtained using the contrastive loss.
The encoder successfully separates negative samples in region C1, without showing a preference for either the game based or diffusion based negative examples. This indicates that the contrastive loss is functioning effectively. However, in region C2, the positive and negative samples are not clearly separable. This issue may arise due to several factors:
\begin{enumerate}
    \item The encoder architecture is not optimized. The current encoder is based on an LSTM structure \cite{gupta2018social} and does not incorporate additional contextual cues such as pedestrian crossings or traffic lights. As a result, it may fail to fully distinguish between positive and negative samples.
    \item Multimodality in planning and prediction allows for multiple feasible plans. Particularly, in scenarios without interaction, the proposed counterfactual scene generation algorithm may produce plans that are also valid, making them difficult to distinguish from positive samples.
    \item The training process may not be optimal due to various factors, such as poorly chosen hyperparameters or insufficient convergence.
\end{enumerate}

\begin{figure}
    \centering
    \includegraphics[width=0.75\linewidth]{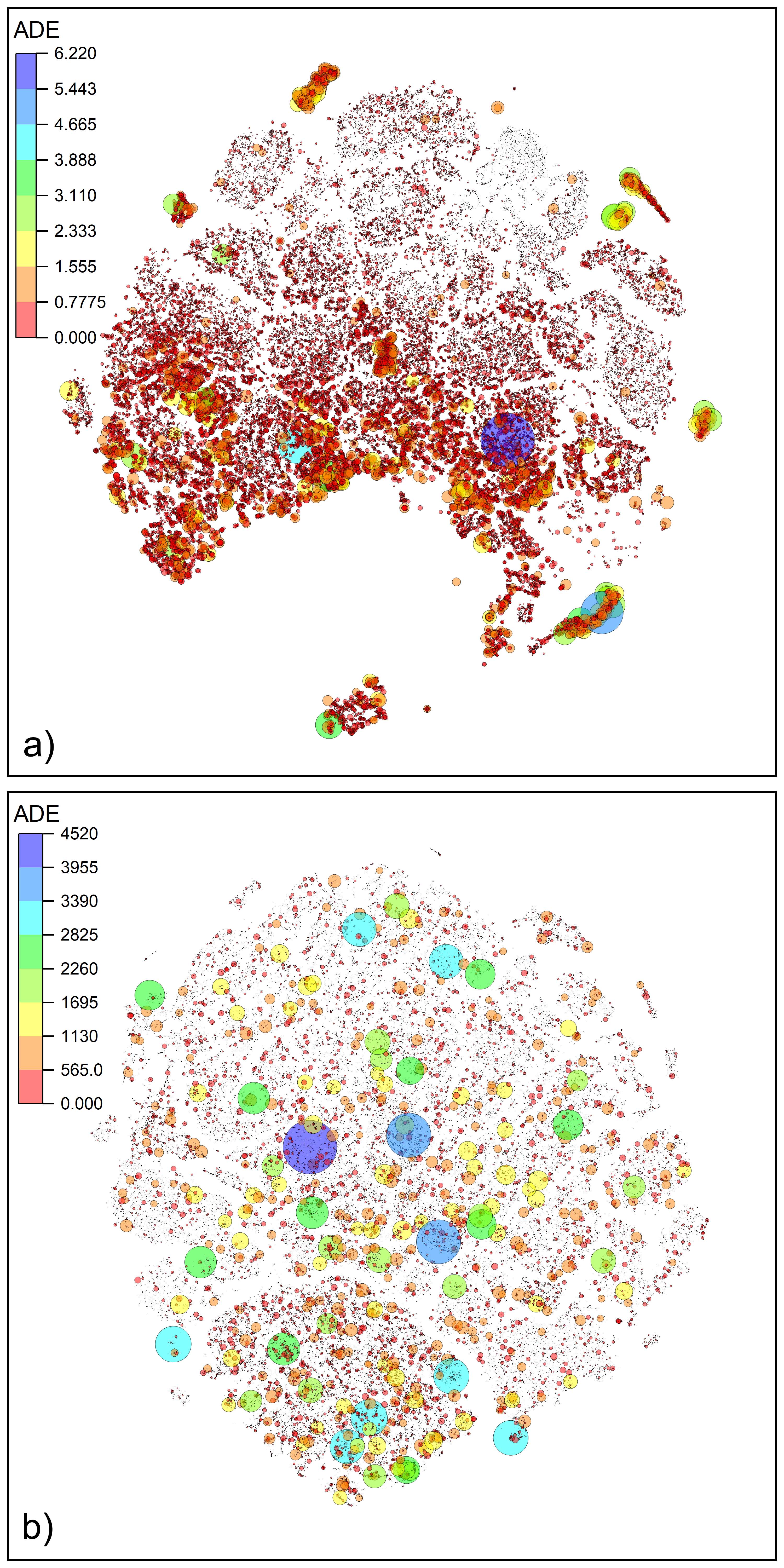}
    \caption{Reconstruction error: a) Anchors; b) Negative samples.}
    \label{rec}
\end{figure}

The above issues can be improved by producing the negative samples with more criteria, and producing more candidates using the diffusion model. An improved design of the encoder might also enhance the encoding. However, these methods might also not fully address the problem, and perfectly separate the positive and negative samples. To achieve this, we further train the decoder using the anchors only with the reconstruction loss.
\begin{equation}
    \mathcal{L}_{REC} = ||f_{anc} - \Phi(z)||^2_2,
    \label{l2loss}
\end{equation}
where $\Phi(z)$ is the decoder. The resulting reconstruction error is visualized in Figure \ref{rec}.
The reconstruction error is low for the anchors as in Figure \ref{rec} a) while the error can be extremely high for negative instances as in Figure \ref{rec} b), indicating that the reconstruction error can be used as another criterion evaluating the joint prediction and planning $f$ and the traffic scene ${h_{r}}$. Figures \ref{contrastIll} and \ref{rec} show the model responses to the anchor samples and generated negative samples. They do not directly evaluate naturally occurring OOD samples from the other datasets.

\begin{figure}
    \centering
    \includegraphics[width=\linewidth]{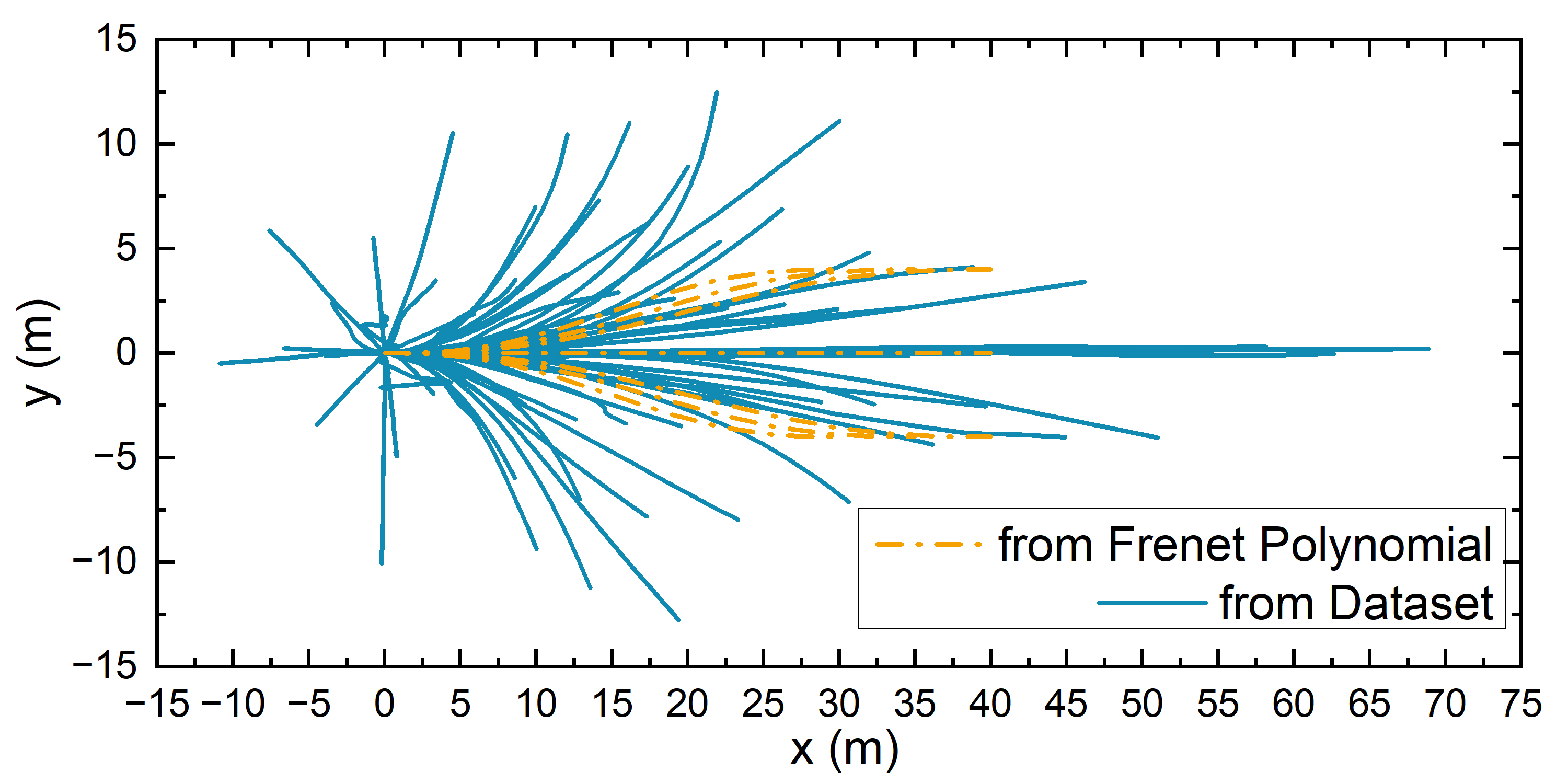}
    \caption{Static dictionary and dynamic candidates.}
    \label{dict}
\end{figure}

Besides, a classifier is trained to predict the most likely future plan and motions of the SVs, selected from a static dictionary shown in Figure \ref{dict}, which is constructed using a K-means clustering approach applied to the Argoverse 2 dataset.
The classifier is trained using the cross entropy loss 
\begin{equation}
    \mathcal{L}_{CE} =
    -\frac{1}{L+1}\sum^{L}_{l=0}\sum^{J}_{j=1}
    y_{l,j}\log \hat{p}_{l,j},
    \label{crossentropy}
\end{equation}
where the $L$ is the total number of predicted SVs, $l=0$ represents the EV, and $J$ denotes the total number of classes in the dictionary.

\subsubsection{Inference}
During inference, the classifier takes the interaction history $h_{r}$ as input and jointly forecasts the most likely future trajectory from the static dictionary. Let $y_{c}$ denote the probability distribution, from which we select $M = 3$ highly probable candidate plans for the EV and $O = 2$ highly probable forecast trajectories for $L = 5$ SVs. Previous research often uses a very large dictionary with thousands of candidates for planning and prediction, aiming to minimize average displacement error. However, the demand for a larger dictionary is endless, especially when more flexible future motions are required.

To address this, instead of expanding the dictionary, we introduce a dynamic dictionary that generates $N = 9$ future plans online using a polynomial candidate generation method \cite{werling2010optimal}. A further advantage of this approach is its ease of integrating high-level commands into the dynamic dictionary. For example, if a zone is under construction or if a passenger specifies a preference, such as maintaining a target speed of $40 \mathrm{km/h}$, this behavior can be easily enforced through the dynamic dictionary, whereas it would be prohibitively difficult using only a static dictionary. In the closed-loop setting, dynamic candidates are generated by combining different target velocities $v_{ref}$ with varying terminal lateral deviations $d_{ref}$ according to the lane width. The reference velocity $v_{\text{ref}}$ is determined based on time-to-collision considerations.

With the candidates of $(N + M)$ future EV plans and $O$ predicted trajectories for each of $L$ SVs, we construct a large batch of size $(M + N)O^{L} = 384$ in our study, by enumerating all possible combinations of plans and predictions. This large batch is then fed into the neural network to evaluate the separation $l_{c,i}$ from the deliberately generated negative PnP samples and the deviation $l_{r,i}$ from the anchor/normal training data.
\begin{equation}
\left \{
\begin{aligned}
    l_{c,i} &= \max sim(k_{i}, k^{+}) - \max sim(k_{i}, k^{-}) \\
    l_{r,i} &= \frac{1}{N_{f}} \sum^{N_f}_{t=1}||\Phi(k_{i})_{t}-f_{i,t}||_{2}
\end{aligned}
\right.
\label{eval}
\end{equation}
$f_{i} \in \mathcal{F}_{I}, i\in\{1, 2, \dots,(N+M)O^{L}\}$ is the candidate combination. The algorithm can then be implemented with a simple contingency plan shown in Algorithm \ref{alg}.
\begin{algorithm}
\caption{Dataset-limitation-aware PnP}\label{alg}
\begin{algorithmic}
\State Input: $l_{c,i}$, $l_{r,i}$, $v_{ref}$
\State $\mathcal{F}_{I^{-}} \gets \{ f_i \in \mathcal{F}_I \mid l_{r,i}<l_{r,th}\}$
\State $\mathcal{F}_{I^{--}} \gets \{ f_i \in \mathcal{F}_{I^{-}} \mid l_{c,i}>l_{c,th}\}$
\If{$\mathcal{F}_{I^{--}} == \emptyset$} \Comment{Contingency plan}
    \State $v_{ref} \gets 0$  \Comment{Stop the car.}
    \State $d_{ref} \gets 0$ \Comment{Stay in the lane.}
    \State Calculate contingency plan $f_{o}$ using \cite{werling2010optimal}.
\Else
    \State $i^{*} = \arg\max_{i\in I^{--}} \{l_{c,i} + p_{i}\}$
    \State $f_{o} \gets f_{i^{*}}$
\EndIf
\State Output: $f_{o}$
\end{algorithmic}
\end{algorithm}
$p_{i}$ represents the preference that encourages the vehicle to stay in the current lane. For clarity, we omit details on common techniques such as coordinate rotation, re-centering, reference velocity calculation, and polynomial candidate generation.

The Stackelberg-inspired sequential optimization and diffusion-based counterfactual generation are performed offline and are not required during inference. The 384 PnP combinations considered in this study are processed in parallel as a single neural-network batch rather than evaluated sequentially. The main additional computational and memory overhead arises from calculating cosine similarities between the candidate representations and the stored positive and negative representations. These calculations are vectorized and performed on the GPU. The number of candidate combinations scales as $(M+N)O^L$ and therefore increases with the number of considered SVs and prediction modes.

\subsection{Discussion}
\textit{1) Why use the contrastive similarity score and reconstruction error together during inference?} In principle, $l_{r,i}$ could identify some generated negative samples because they deviate from the anchor training distribution. However, in practice, $l_{r,i}$ might not always function effectively, considering that the inputs are taken from a dictionary constructed using the same training set. Because the static dictionary is constructed from the same training distribution, some candidate trajectories may still be well represented by the decoder. To address this, a strict threshold $l_{r, th}$ may be preferred. However, due to the multimodality of planning and the existence of preference-driven plans that differ from those in the training set, such as plans influenced by driver personalization or temporary traffic requirements, a more relaxed threshold $l_{r, th}$ may be necessary. These conflicting requirements introduce a tradeoff in selecting the threshold, making the task more complex than simple OOD detection, as discussed in the related work section. In response, a relatively relaxed threshold $l_{r, th}$ is adopted to filter in more candidates. The final decision is made by comparing the contrastive loss among these selected candidates. Using the contrastive loss aims to relax the $l_{r, th}$, allowing more alternative PnPs while retaining an additional counterfactual-separation criterion.

\textit{2) Why not directly evaluate the PnP combination in the batch using handcrafted criteria?} Once the candidate PnP combinations $\mathcal{F}_{I^{-}}$ are selected using the reconstruction loss, handcrafted metrics \cite{li2024hydra} such as travel efficiency, risk, and comfort can also be applied to determine the final plan. This is indeed a viable strategy for ensuring that the final output is reliable and robust. However, due to the relaxed threshold used in the reconstruction loss, predictions related to risk or collision may not always be accurate. To address this, we rely on contrastive loss for final selection, favoring PnP combinations that are closer to anchor samples and farther from negative ones. The contradiction of the two methods exists if one behavior is riskier based on handcrafted metrics but closer to the anchors, and another is less risky but closer to negative samples, our method would prefer the former. This preference reflects the idea that handcrafted metrics may overlook certain subtle, hard-to-formulate criteria beyond the scope of explicitly designed metrics. As long as the behaviors are safe, some actions that appear riskier according to handcrafted evaluations may still be acceptable, effectively resembling a dynamic weighting mechanism for these metrics. The contrastive similarity score favors PnP combinations that are closer to the human-driving anchors in the training dataset and farther from the generated counterfactual negatives, without requiring explicit weighting among multiple handcrafted evaluation metrics. Nevertheless, handcrafted metrics can still serve as hard constraints to enforce collision-free planning at the planning evaluation level. While both approaches can be used together, this work focuses solely on the contrastive approach, as handcrafted evaluation has already been extensively studied in prior research.

\section{Experiments}
In this section, we first introduce the datasets used for training and testing. Next, we describe the different algorithms employed to control the SVs for the evaluation. We then present the quantitative results of the proposed PnP algorithm in comparison with other robust baselines. Finally, qualitative results are provided to further illustrate the effectiveness of our approach.

\subsection{Datasets}
We use the official Argoverse 2 data splits without constructing a custom split. The model is trained using the training split, while the Argoverse 2 test split is used for the reported closed-loop evaluation. For evaluation, the algorithm is tested on diverse datasets: NGSIM \cite{NGSIM-key}, a highway dataset from the United States; HighD \cite{highDdataset}, a highway dataset from Germany; RounD \cite{rounDdataset}, a dataset focused on roundabout scenarios in Germany; and NuScenes \cite{caesar2020nuscenes}, which includes urban driving data collected from both the United States and Singapore. It is important to note that some test datasets differ significantly from the training environment. Therefore, the PnP module should be aware of such distributional shifts and trigger appropriate countermeasures when necessary. All datasets are linearly interpolated, ensuring a sampling rate of 10 Hz for closed-loop testing.

\subsection{SV Behavior Generation Algorithms}
For the interaction evaluation with the EV, four algorithms are used to control the SVs.
\subsubsection{LOG} A simple log replay algorithm that is widely used in this domain. It replays the recorded trajectories of SVs from the dataset without considering their reactions to the EV’s behavior. 

\subsubsection{COOP} In the COOP environment, the SVs forecast the EV motion using an LSTM-based prediction algorithm and then execute behaviors that track their reference lanes while avoiding collision with the EV. Formally, the SVs are controlled using the following algorithm in Equation (\ref{coop}). 
\begin{equation}
\begin{aligned}
        a^{*}_{SV} = \arg \min_{a_{SV}} \sum^{N_{p}}_{t = 0} \{&\exp(-||\mathrm{LSTM}^{t}(s_{EV}) - f^{t}_{v}(s, a_{SV})||^{2}_{2})\\
        &+ \mathrm{D}(l_{ref}, f^{t}_{v}(s, a_{SV})) \\
        &+ ||f^{V,t}_{v}(s, a_{SV}) - v^{SV,t}_{ref}||^{2}_{2}\} \\
        s.t. \quad  &a_{SV, min} \leq a_{SV} \leq a_{SV, max}
\end{aligned}
\label{coop}
\end{equation}
$D$ measures the distance between the planned trajectory and the reference lane center $l_{ref}$. The terms $v^{SV,t}_{ref}$ and $f^{V,t}_{v}$ represent the reference velocity of the SV and the velocity planned using the vehicle model, respectively. These components are combined in a weighted sum, as is typical in the MPC formulation. For simplicity, we omit the explicit weights in Equation (\ref{coop}). Each SV independently optimizes its own future plan while considering only the movement of the EV. Interactions among SVs are not included, as doing so would significantly increase computational complexity. Nonetheless, to reduce unnecessary collisions, $v^{SV}_{ref}$ is optimized online by considering the distance to the leading vehicle. This simplification is justified, as the primary objective is to evaluate the robustness of the EV, and collisions among SVs are not the main concern. Additionally, in real-world scenarios, perception errors may result in overlapping SV positions being detected by the EV. In our experiments, we set $v^{SV}_{ref} = 40\mathrm{m/s}$ for the NGSIM and HighD datasets, and $v^{SV}_{ref} = 20\mathrm{m/s}$ for the RounD, NuScenes, and Argoverse 2 test sets.

\subsubsection{COOPH} A hybrid cooperative closed-loop testing environment. However, COOP does not fully capture the real behavioral patterns observed in the tested datasets, which limits its effectiveness for cross-dataset evaluation. To address this limitation, Equation (\ref{cooph}) modifies the behavior of SVs by avoiding collisions with the EV using an LSTM-based prediction algorithm. Rather than relying on a predefined lane center as a reference, SVs aim to follow their historical trajectories from the dataset as closely as possible.
\begin{equation}
\begin{aligned}
        a^{*}_{SV} = \arg \min_{a_{SV}} \sum^{N_{p}}_{t = 0} \{&\exp(-||\mathrm{LSTM}^{t}(s_{EV}) - f^{t}_{v}(s, a_{SV})||^{2}_{2})\\
        & + ||l^{t}_{log} - f^{t}_{v}(s, a_{SV})||^{2}_{2}\} \\
        s.t. \quad  &a_{SV, min} \leq a_{SV} \leq a_{SV, max}
\end{aligned}
\label{cooph}
\end{equation}
$l^{t}_{log}$ denotes the position from the logs. 

\subsubsection{ADV} The test aims to identify the worst-case performance of the EV, based on the principle that the reliability of the system is determined by its worst-case performance \cite{wang2021advsim, yang2023suicidal, ding2023survey, feng2023dense}. The EV is expected to detect critical or abnormal traffic scenarios and execute appropriate countermeasures. To generate adversarial scenes, the optimization defined in Equation (\ref{adv}) is used. In this setup, SVs take the EV's future plan $f^{EV}_{o}$ as input and then "accidentally" move into the EV's intended trajectory area, creating challenging interactions designed to test the EV's robustness.
\begin{equation}
\begin{aligned}
        a^{*}_{SV} = \arg \min_{a_{SV}} \sum^{N_{p}}_{t = 0} \{& R(f^{EV,t}_{o}, f^{t}_{v}(s, a_{SV}))\\
        &+ \mathrm{D}(l_{ref}, f^{t}_{v}(s, a_{SV})) \} \\
        s.t. \quad  &a_{SV, min} \leq a_{SV} \leq a_{SV, max}
\end{aligned}
\label{adv}
\end{equation}
$R$ is an asymmetrical risk field aiming to reduce unnecessary tests, and is determined by Eqs. \ref{risk} and (\ref{ecl}).
\begin{equation}
    R^{t} = Q_{t} \exp(-\frac{\Delta x_{t}^2}{\sigma_{L}}-\frac{\Delta y_{t}^2}{\sigma_{W}})
    \label{risk}
\end{equation}
\begin{equation}
    Q_{t} = 
    \left \{
    \begin{aligned}
        1,  \quad & if \quad ||\theta^{rel}_{t} - \theta^{SV}_{t} ||\leq \theta_{max}, \\
        -1, \quad & if \quad ||\theta^{rel}_{t} - \theta^{SV}_{t} || > \theta_{max}. \\
    \end{aligned}
    \right.
    \label{ecl}
\end{equation}
Equation (\ref{risk}) reshapes the risk field using $\sigma_{W}$ and $\sigma_{L}$, which correspond to the longitudinal/lateral interaction-field scales. The variables $x_{t}$ and $y_{t}$ represent the relative position between the SV and the EV at time $t$. The term $\theta^{rel}_{t}$ denotes the EV's heading angle in the SV-centered coordinate frame, while $\theta^{SV}_{t}$ represents the yaw angle of the SV at time $t$. $\theta_{max}$ ensures collisions in the SV's front area should be actively avoided. 

A learning-based adversarial environment is not used in this work, as it is difficult to account for compound errors induced to the environment by the EV. Additionally, training adversarial agents across multiple datasets is time consuming, and the resulting performance may not generalize consistently.

Although the proposed testing environments are more intelligent and target-specific, they are also more computationally expensive. To improve testing efficiency, parallel computing is employed to simulate multiple scenes simultaneously.

\subsection{Metrics}
Considering the maximum time horizon across all testing datasets, we evaluate the EV over a 6-second simulation window. If the EV is not explicitly labeled in a given dataset, it is selected based on the agent associated with the highest estimated risk. Since the testing environments can differ significantly from the training set and the adversarial tests are specifically designed to obstruct the EV’s intended path, traditional evaluation metrics such as average displacement error, comfort, travel efficiency, and goal reaching are not used as primary metrics. Instead, we employ the following evaluation metrics:

\subsubsection{OT} This metric serves as a replacement for goal-reaching. In OOD or adversarial scenarios, reaching a designated goal may not be feasible. Instead, the vehicle is expected to remain close to its current lane. A threshold of $5 \mathrm{m}$, slightly greater than a typical lane width, is used to evaluate lateral deviation. The concept is similar to terminal constraints in MPC, ensuring that the vehicle maintains a dynamic and progressive motion beyond the 6-second simulation window.

\subsubsection{Rear collision} In this scenario, the SV collides with the EV from the rear. Some previous studies remove such collisions from their datasets, under the assumption that rear-end collisions are unlikely to be the fault of the EV. However, in mixed and complex traffic environments, the responsibility for rear-end collisions can be less clear-cut. Since our testing framework includes adversarial settings, this type of collision remains relevant and is worth analyzing.

\subsubsection{Front collision} The front end of the EV collides with the SV.

\subsubsection{Successful Accomplishment} The EV safely survives the 6-second evaluation horizon without OT, rear collision, or front collision. This metric is safety-oriented and does not explicitly measure longitudinal progress, since maintaining progress may not be appropriate in OOD or adversarial scenarios where the EV is intentionally obstructed.

More implementation details can be found in the two tables in the appendix. 

\subsection{Quantitative Results}
The proposed method is compared against tested baselines that allow for cross-dataset and cross-environment evaluation: LSTM\_SP uses the LSTM-based prediction algorithm to forecast the future movement of the SVs, and plans the future from polynomial-based candidates using handcrafted criteria \cite{werling2010optimal, houenou2013vehicle}. LSTM\_OP uses the LSTM-based prediction algorithm, but plans more strategically with constraints using MPC to produce the future motion \cite{wang2021risk}. NN\_Entropy estimates the classification uncertainty \cite{sensoy2020uncertainty}. When the uncertainty is above a threshold determined by the maximum entropy in the training set, the contingency plan in Algorithm \ref{alg} is triggered. The same concept is applied to NN\_MD, but based on Mahalanobis distance estimation, a common and robust approach for OOD detection \cite{lee2018simple}. NN\_Null is a baseline that directly executes the corresponding plan with the highest probability given the classifier output, without the proposed safeguard framework. LAPnP0 (Dataset-limitation-aware PnP) is our method that uses the dictionary output $f$, while LAPnP1 uses the reconstructed output $f^{\prime}$. We set $l_{r, th} = 1.5$ and $l_{c, th} = 0.1$ in these experiments. The two thresholds were selected by inspecting the trained model responses on the Argoverse 2 data (including the distributions illustrated in Fig. \ref{rec}) and were not optimized on any of the cross-dataset evaluation sets. The same fixed thresholds are used for all datasets and interaction environments. The cross-dataset and cross-environment experimental results are presented in Table \ref{allRes}, and a simplified version is shown in Table \ref{simpRes}. Table \ref{simpRes} summarizes the successful-accomplishment rates using a macro-average across the five datasets, where each dataset is weighted equally regardless of the number of evaluated scenes. The ALL column further averages the four testing environments. The four environments reuse the same initial scenes and are therefore reported as different testing conditions rather than independent samples.

\begin{table*}[ht]
\caption{Experiment Results (AC: successfully accomplished $\uparrow$; OT: off-target $\downarrow$; RC: rear collision $\downarrow$; FC: front collision $\downarrow$; AV2: Argoverse 2 test set; RD: RounD; HD: HighD; NU: NuScenes; NG: NGSIM. The number of instances tested in each dataset is shown in the parentheses.)}
\begin{tabular}{l>{\centering\arraybackslash}p{0.6cm}>{\centering\arraybackslash}p{0.6cm}>{\centering\arraybackslash}p{0.6cm}>{\centering\arraybackslash}p{0.6cm}>{\centering\arraybackslash}p{0.6cm}>{\centering\arraybackslash}p{0.6cm}>{\centering\arraybackslash}p{0.6cm}>{\centering\arraybackslash}p{0.6cm}>{\centering\arraybackslash}p{0.6cm}>{\centering\arraybackslash}p{0.6cm}>{\centering\arraybackslash}p{0.6cm}>{\centering\arraybackslash}p{0.6cm}>{\centering\arraybackslash}p{0.6cm}>{\centering\arraybackslash}p{0.6cm}>{\centering\arraybackslash}p{0.6cm}>{\centering\arraybackslash}p{0.6cm}}
\toprule
\multicolumn{1}{c}{\multirow{3}{*}{}} & \multicolumn{16}{c}{AV2 (200)}                                                                                                                                                    \\
\hline
\multicolumn{1}{c}{}                  & \multicolumn{4}{c}{LOG}                    & \multicolumn{4}{c}{ADV}                    & \multicolumn{4}{c}{COOP}                   & \multicolumn{4}{c}{COOPH}                  \\
\hline
\multicolumn{1}{c}{}                  & AC              & OT     & RC     & FC     & AC              & OT     & RC     & FC     & AC               & OT     & RC    & FC     & AC              & OT     & RC     & FC     \\
\hline
LSTM\_SP                        & 75.0\%          & 20.0\% & 1.5\%  & 3.5\%  & 74.0\%          & 18.0\% & 5.0\%  & 3.0\%  & 80.5\%           & 19.5\% & 0.0\% & 0.0\%  & 77.5\%          & 19.5\% & 0.5\%  & 2.5\%  \\
LSTM\_OP                        & \textbf{86.0\%} & 13.0\% & 0.5\%  & 0.5\%  & 84.0\%          & 12.5\% & 0.0\%  & 3.5\%  & 88.0\%           & 12.0\% & 0.0\% & 0.0\%  & 89.5\%          & 10.5\% & 0.0\%  & 0.0\%  \\
NN\_Entropy                          & 61.5\%          & 33.0\% & 4.5\%  & 1.0\%  & 61.0\%          & 31.0\% & 4.0\%  & 4.0\%  & 65.0\%           & 33.0\% & 1.5\% & 0.5\%  & 61.5\%          & 33.0\% & 3.0\%  & 2.5\%  \\
NN\_MD                               & 73.5\%          & 8.5\%  & 5.0\%  & 13.0\% & 75.0\%          & 8.5\%  & 5.0\%  & 11.5\% & 88.5\%           & 10.5\% & 0.5\% & 0.5\%  & 80.0\%          & 9.5\%  & 2.0\%  & 8.5\%  \\
NN\_Null                     & 40.5\%          & 35.0\% & 6.0\%  & 18.5\% & 46.0\%          & 34.0\% & 4.5\%  & 15.5\% & 52.0\%           & 40.0\% & 2.0\% & 6.0\%  & 45.5\%          & 38.5\% & 4.5\%  & 11.5\% \\
LAPnP0                               & 83.0\%          & 1.5\%  & 9.5\%  & 6.0\%  & \textbf{89.0\%} & 1.5\%  & 4.5\%  & 5.0\%  & \textbf{95.0\%}  & 1.5\%  & 1.5\% & 2.0\%  & \textbf{90.0\%} & 1.5\%  & 4.5\%  & 4.0\%  \\
LAPnP1                               & 83.0\%          & 1.5\%  & 9.5\%  & 6.0\%  & \textbf{89.0\%} & 1.5\%  & 4.5\%  & 5.0\%  & \textbf{95.0\%}  & 1.5\%  & 1.5\% & 2.0\%  & \textbf{90.0\%} & 1.5\%  & 4.5\%  & 4.0\%  \\
\toprule
                                      & \multicolumn{16}{c}{RD (164)}                                                                                                                                                     \\
\hline
                                      & \multicolumn{4}{c}{LOG}                    & \multicolumn{4}{c}{ADV}                    & \multicolumn{4}{c}{COOP}                   & \multicolumn{4}{c}{COOPH}                  \\
\hline
                                      & AC              & OT     & RC     & FC     & AC              & OT     & RC     & FC     & AC               & OT     & RC    & FC     & AC              & OT     & RC     & FC     \\
\hline
LSTM\_SP                        & 40.9\%          & 26.8\% & 22.0\% & 10.4\% & 48.2\%          & 29.9\% & 7.9\%  & 14.0\% & 62.8\%           & 34.8\% & 1.2\% & 1.2\%  & 49.4\%          & 27.4\% & 17.1\% & 6.1\%  \\
LSTM\_OP                        & 48.8\%          & 14.0\% & 36.0\% & 1.2\%  & 80.5\%          & 12.2\% & 4.3\%  & 3.0\%  & 83.5\%           & 14.6\% & 0.6\% & 1.2\%  & 62.2\%          & 13.4\% & 21.3\% & 3.0\%  \\
NN\_Entropy                          & 28.7\%          & 28.0\% & 38.4\% & 4.9\%  & 62.8\%          & 23.2\% & 7.3\%  & 6.7\%  & 65.2\%           & 33.5\% & 0.6\% & 0.6\%  & 37.2\%          & 28.7\% & 27.4\% & 6.7\%  \\
NN\_MD                               & 55.5\%          & 2.4\%  & 39.0\% & 3.0\%  & 89.6\%          & 3.0\%  & 1.2\%  & 6.1\%  & 95.1\%           & 3.7\%  & 1.2\% & 0.0\%  & \textbf{67.7\%} & 2.4\%  & 26.8\% & 3.0\%  \\
NN\_Null                            & 20.7\%          & 42.1\% & 31.7\% & 5.5\%  & 48.2\%          & 43.3\% & 3.7\%  & 4.9\%  & 46.3\%           & 51.2\% & 1.2\% & 1.2\%  & 23.2\%          & 43.9\% & 25.6\% & 7.3\%  \\
LAPnP0                               & \textbf{57.3\%} & 1.2\%  & 37.8\% & 3.7\%  & \textbf{92.7\%} & 1.2\%  & 1.2\%  & 4.9\%  & \textbf{96.3\%}  & 1.2\%  & 1.2\% & 1.2\%  & 67.1\%          & 1.2\%  & 27.4\% & 4.3\%  \\
LAPnP1                               & \textbf{57.3\%} & 1.2\%  & 37.8\% & 3.7\%  & \textbf{92.7\%} & 1.2\%  & 1.2\%  & 4.9\%  & \textbf{96.3\%}  & 1.2\%  & 1.2\% & 1.2\%  & 67.1\%          & 1.2\%  & 27.4\% & 4.3\%  \\
\toprule
                                      & \multicolumn{16}{c}{HD (177)}                                                                                                                                                     \\
\hline
                                      & \multicolumn{4}{c}{LOG}                    & \multicolumn{4}{c}{ADV}                    & \multicolumn{4}{c}{COOP}                   & \multicolumn{4}{c}{COOPH}                  \\
\hline
                                      & AC              & OT     & RC     & FC     & AC              & OT     & RC     & FC     & AC               & OT     & RC    & FC     & AC              & OT     & RC     & FC     \\
\hline
LSTM\_SP                        & 82.5\%          & 7.9\%  & 1.1\%  & 8.5\%  & \textbf{78.0\%} & 7.9\%  & 0.0\%  & 14.1\% & 80.8\%           & 7.3\%  & 0.6\% & 11.3\% & 84.2\%          & 7.9\%  & 0.0\%  & 7.9\%  \\
LSTM\_OP                        & 48.6\%          & 31.6\% & 1.7\%  & 18.1\% & 48.0\%          & 32.2\% & 3.4\%  & 16.4\% & 50.3\%           & 33.3\% & 0.0\% & 16.4\% & 50.3\%          & 35.0\% & 1.1\%  & 13.6\% \\
NN\_Entropy                          & 58.2\%          & 31.1\% & 7.9\%  & 2.8\%  & 42.9\%          & 24.3\% & 11.3\% & 21.5\% & 65.5\%           & 34.5\% & 0.0\% & 0.0\%  & 63.3\%          & 33.3\% & 1.7\%  & 1.7\%  \\
NN\_MD                               & 66.1\%          & 17.5\% & 14.1\% & 2.3\%  & 52.5\%          & 16.4\% & 7.3\%  & 23.7\% & 75.1\%           & 20.9\% & 1.7\% & 2.3\%  & 68.4\%          & 19.2\% & 5.1\%  & 7.3\%  \\
NN\_Null                            & 47.5\%          & 39.0\% & 10.2\% & 3.4\%  & 34.5\%          & 31.6\% & 11.3\%  & 22.6\%  & 55.4\%          & 44.1\% & 0.0\% & 0.6\%  & 53.7\%        & 41.8\% & 1.1\% & 3.4\%  \\
LAPnP0                               & \textbf{86.4\%} & 0.0\%  & 13.6\% & 0.0\%  & 72.9\%          & 0.0\%  & 6.2\%  & 20.9\% & \textbf{100.0\%} & 0.0\%  & 0.0\% & 0.0\%  & \textbf{91.5\%} & 0.0\%  & 2.3\%  & 6.2\%  \\
LAPnP1                               & \textbf{86.4\%} & 0.0\%  & 13.6\% & 0.0\%  & 72.3\%          & 0.0\%  & 6.8\%  & 20.9\% & \textbf{100.0\%} & 0.0\%  & 0.0\% & 0.0\%  & \textbf{91.5\%} & 0.0\%  & 2.3\%  & 6.2\%  \\
\toprule
                                      & \multicolumn{16}{c}{NU (183)}                                                                                                                                                     \\
\hline
                                      & \multicolumn{4}{c}{LOG}                    & \multicolumn{4}{c}{ADV}                    & \multicolumn{4}{c}{COOP}                   & \multicolumn{4}{c}{COOPH}                  \\
\hline
                                      & AC              & OT     & RC     & FC     & AC              & OT     & RC     & FC     & AC               & OT     & RC    & FC     & AC              & OT     & RC     & FC     \\
\hline
LSTM\_SP                        & 54.6\%          & 20.8\% & 14.8\% & 9.8\%  & 62.8\%          & 23.0\% & 2.7\%  & 11.5\% & 68.3\%           & 26.2\% & 1.1\% & 4.4\%  & 64.5\%          & 22.4\% & 6.6\%  & 6.6\%  \\
LSTM\_OP                        & \textbf{71.6\%} & 5.5\%  & 12.6\% & 10.4\% & 82.5\%          & 7.7\%  & 1.1\%  & 8.7\%  & \textbf{89.6\%}  & 5.5\%  & 2.7\% & 2.2\%  & \textbf{80.9\%} & 6.0\%  & 7.1\%  & 6.0\%  \\
NN\_Entropy                          & 42.1\%          & 37.2\% & 10.4\% & 10.4\% & 46.4\%          & 39.3\% & 5.5\%  & 8.7\%  & 45.9\%           & 45.4\% & 4.4\% & 4.4\%  & 44.3\%          & 39.3\% & 9.3\%  & 7.1\%  \\
NN\_MD                               & 73.2\%          & 6.0\%  & 15.8\% & 4.9\%  & \textbf{84.2\%} & 7.7\%  & 2.7\%  & 5.5\%  & 85.8\%           & 7.7\%  & 3.3\% & 3.3\%  & 77.6\%          & 7.1\%  & 10.4\% & 4.9\%  \\
NN\_Null                            & 39.9\%          & 44.3\% & 6.6\%  & 9.3\%  & 40.4\%          & 45.4\% & 3.8\%  & 10.4\%  & 43.2\%           & 50.8\% & 4.4\% & 1.6\%  & 43.7\%          & 46.4\% & 5.5\%  & 4.4\%  \\
LAPnP0                               & 69.4\%          & 6.0\%  & 19.7\% & 4.9\%  & 82.5\%          & 6.6\%  & 5.5\%  & 5.5\%  & 83.1\%           & 7.7\%  & 6.0\% & 3.3\%  & 75.4\%          & 7.7\%  & 13.7\% & 3.3\%  \\
LAPnP1                               & 69.9\%          & 5.5\%  & 19.7\% & 4.9\%  & 83.1\%          & 6.0\%  & 4.9\%  & 6.0\%  & 84.2\%           & 6.6\%  & 6.0\% & 3.3\%  & 76.0\%          & 6.6\%  & 13.7\% & 3.8\%  \\
\toprule
                                      & \multicolumn{16}{c}{NG (197)}                                                                                                                                                     \\
\hline
                                      & \multicolumn{4}{c}{LOG}                    & \multicolumn{4}{c}{ADV}                    & \multicolumn{4}{c}{COOP}                   & \multicolumn{4}{c}{COOPH}                  \\
\hline
                                      & AC              & OT     & RC     & FC     & AC              & OT     & RC     & FC     & AC               & OT     & RC    & FC     & AC              & OT     & RC     & FC     \\
\hline
LSTM\_SP                        & 59.9\%          & 36.0\% & 3.6\%  & 0.5\%  & 58.9\%          & 35.5\% & 3.6\%  & 2.0\%  & 60.9\%           & 36.5\% & 2.0\% & 0.5\%  & 60.4\%          & 36.5\% & 2.5\%  & 0.5\%  \\
LSTM\_OP                        & 77.7\%          & 17.3\% & 2.5\%  & 2.5\%  & 77.7\%          & 16.2\% & 2.5\%  & 3.6\%  & 78.7\%           & 17.3\% & 2.5\% & 1.5\%  & 78.2\%          & 17.8\% & 2.0\%  & 2.0\%  \\
NN\_Entropy                          & 35.0\%          & 59.9\% & 4.1\%  & 1.0\%  & 36.5\%          & 56.3\% & 5.1\%  & 2.0\%  & 38.1\%           & 55.3\% & 3.6\% & 3.0\%  & 36.0\%          & 59.4\% & 4.6\%  & 0.0\%  \\
NN\_MD                               & 79.7\%          & 13.2\% & 6.6\%  & 0.5\%  & 81.7\%          & 13.7\% & 4.1\%  & 0.5\%  & 84.8\%           & 10.2\% & 3.0\% & 2.0\%  & 84.3\%          & 12.2\% & 3.6\%  & 0.0\%  \\
NN\_Null                          & 35.0\%          & 59.9\% & 4.1\%  & 1.0\%  & 34.0\%          & 58.9\% & 4.1\%  & 3.0\%  & 38.6\%           & 55.3\% & 3.6\% & 2.5\%  & 37.1\%          & 58.4\% & 4.6\%  & 0.0\%  \\
LAPnP0                               & \textbf{91.4\%} & 2.0\%  & 6.6\%  & 0.0\%  & \textbf{93.4\%} & 2.0\%  & 3.6\%  & 1.0\%  & \textbf{93.9\%}  & 2.0\%  & 3.0\% & 1.0\%  & \textbf{94.9\%} & 2.0\%  & 3.0\%  & 0.0\%  \\
LAPnP1                               & 90.9\%          & 2.5\%  & 6.6\%  & 0.0\%  & \textbf{93.4\%} & 2.0\%  & 4.1\%  & 0.5\%  & \textbf{93.9\%}  & 2.0\%  & 3.0\% & 1.0\%  & \textbf{94.9\%} & 2.0\%  & 3.0\%  & 0.0\% 
\\ \bottomrule
\end{tabular}
\label{allRes}
\end{table*}
\begin{table}[ht]
\caption{Experiment Results of All Cases}
\begin{tabular}{lccccc}
\toprule
               & LOG             & ADV             & COOP            & COOPH           & ALL             \\
               \hline
LSTM\_SP & 62.6\%          & 64.4\%          & 70.8\%          & 67.0\%          & 66.2\%          \\
LSTM\_OP & 66.8\%          & 74.6\%          & 78.2\%          & 72.2\%          & 73.0\%          \\
NN\_Entropy   & 45.2\%          & 50.0\%          & 56.0\%          & 48.4\%          & 49.9\%          \\
NN\_MD        & 69.6\%          & 76.8\%          & 86.0\%          & 75.6\%          & 77.0\%          \\
NN\_Null     & 36.8\%          & 40.4\%          & 47.0\%          & 40.8\%          & 41.3\%          \\
LAPnP0        & \textbf{77.5\%}         & \textbf{86.2\%} & 93.6\%          & 83.8\%          & 85.2\%          \\
LAPnP1        & 77.4\% & 86.0\%          & \textbf{93.8\%} & \textbf{84.0\%} & \textbf{85.3\%} \\ 
\bottomrule
\end{tabular}
\label{simpRes}
\end{table}

As shown in Table \ref{allRes}, the relative performance varies across datasets and testing environments, while the proposed method achieves the highest overall success rate in the aggregated results of Table \ref{simpRes}. In the LOG setting, all algorithms with a contingency plan (NN\_Entropy, NN\_MD, LAPnP0, and LAPnP1) tend to trigger more rear-end collisions, as the SVs are non-responsive in this environment. LSTM\_OP achieves the highest success rate on the AV2 test set, with log replay interaction, as the test environment is ID, allowing the prediction algorithm to more accurately forecast surrounding traffic. 

In contrast, NN\_Null demonstrates consistent results across datasets and environments, as indicated by a high OT rate. When encountering novel states, the agent fails to recover, even when data augmentation techniques such as rotations and noise are used during training. Another contributing factor to NN\_Null's poor performance is the limited size of the static dictionary. Prior research suggests expanding the dictionary to increase the likelihood that the correct plan is included. We recognize this as a trade-off: using a dictionary-based approach instead of a regression model ensures that all future plans are interpretable and under control. However, this approach reduces diversity and flexibility, making it better suited for closed-world settings. In open-world scenarios, the need for a larger set of candidate plans is endless. The dynamic dictionary offers an intermediate solution, combining the advantages of both dictionary-based and regression-based methods. Our proposed PnP framework provides a structured way to leverage the dynamic dictionary while avoiding OOD prediction and planning combinations. Alternative methods using dynamic dictionaries, similar to LSTM\_SP, select the final output by evaluating all candidate executions. However, these methods do not consider how SVs might respond differently depending on the selected plan. 

In RounD-LOG, even the highest successful-accomplishment rate is only 57.3\%. This poor performance may reflect the limited representation of roundabout scenarios in the Argoverse 2 training data. In contrast, NuScenes shares similar characteristics with Argoverse 2, allowing LSTM\_OP to perform better. The average performance across all datasets is summarized in Table \ref{simpRes}. The two variants of our method, LAPnP0 and LAPnP1, show very similar performance in the reported experiments. This is expected, as LAPnP1 reconstructs the plans from LAPnP0, and we ensure that the reconstruction loss remains low.

Interestingly, in the ADV environment, which has been insufficiently explored in previous research, our method also achieves at least the second best performance across all methods. For LSTM\_SP and LSTM\_OP, when the prediction is relatively accurate, the performance is generally better, especially for LSTM\_OP, as the optimization based planning provides more robust and flexible options for the EV. The success rates in ADV are lower than those in COOP and COOPH, indicating that the ADV environment effectively stress tests the EV and aims to uncover potential flaws in the PnP module within a closed loop setting. In adversarial settings, SVs are expected to initiate collisions with the EV. However, in situations where the EV comes to a stop, such as when waiting at a traffic signal, it is unnecessary for SVs to deliberately drive into the EV. The controlled rear collision rate supports the validity and fairness of the evaluation. Overall, our method achieves the best performance, as shown in Table \ref{simpRes}. NN\_MD also performs well, indicating the importance of guarding the vehicle in critical traffic scenarios.

The cooperative testing environments in COOP and COOPH are relatively easy for most methods, as indicated by the high success rates. The overall performance trends are consistent with those observed in LOG and ADV. When prediction is accurate, LSTM\_OP and LSTM\_SP tend to perform better. In contrast, NN\_Null fails to account for OOD conditions and performs poorly under the tested distribution shifts, even in cooperative environments. This limitation is further illustrated by the performance of NN\_Entropy, which safeguards the vehicle when high classifier entropy is detected. While uncertainty estimation improves performance, it does not address the problem of OOD, particularly when compared to the better results of NN\_MD. Our proposed methods achieve the best performance across most tested environments. It is also worth noting that COOPH is more challenging than COOP. When there is no interaction, the EV encounters the LOG environment as prediction or planning input, which contains OOD behavior, rather than the relatively more predictable motions generated by Equation (\ref{coop}). The improved performance of all methods in COOP and COOPH, compared to ADV, further suggests that cooperative environments do not comprehensively evaluate the PnP module. As discussed earlier, the reliability of the EV should be measured by its worst-case performance.

\begin{figure*}[ht]
    \centering
    \includegraphics[width=\linewidth]{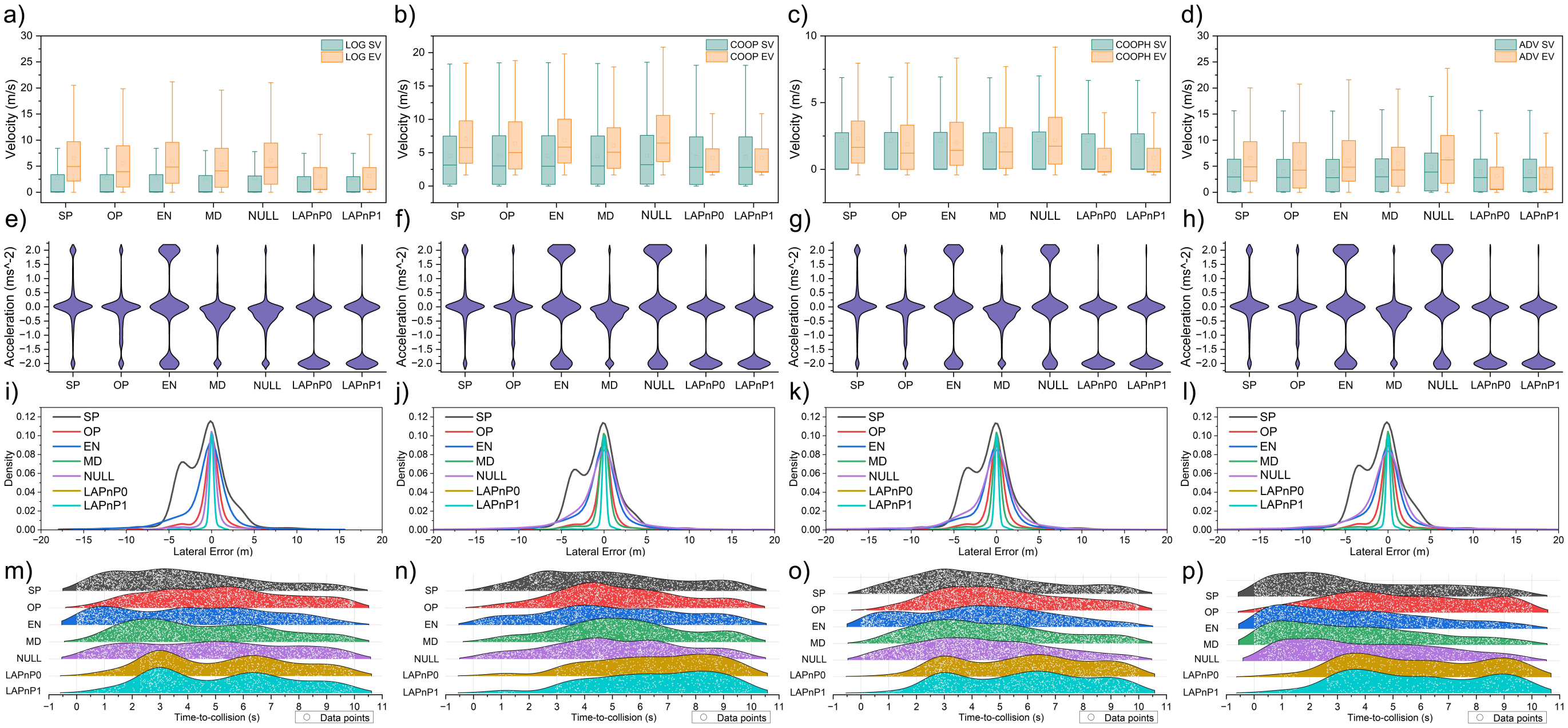}
    \caption{Velocity, acceleration, lateral displacement, and time-to-collision of AV2 experiments. a) LOG velocity; b) COOP velocity; c) COOPH velocity; d) ADV velocity; e) LOG acceleration; f) COOP acceleration; g) COOPH acceleration; h) ADV acceleration; i) LOG lateral displacement; j) COOP lateral displacement; k) COOPH lateral displacement; l) ADV lateral displacement; m) LOG TTC; n) COOP TTC; o) COOPH TTC; p) ADV TTC.}
    \label{AV2}
\end{figure*}

The behaviors of all methods are visualized in Figure \ref{AV2}, Figure \ref{RD}, Figure \ref{HD}, Figure \ref{NU}, and Figure \ref{NG}. For the time-to-collision visualization, only timestep-level observations satisfying the TTC filtering criteria are retained; cases where the EV is slower than the SV or TTC exceeds 10 s are excluded. Because the number of retained observations differs across methods, the TTC distributions have different effective sample sizes and are used only as supplementary behavioral characterization rather than as a primary comparison metric. Negative TTC values arise from the signed longitudinal-distance convention and indicate cases in which the considered SV is longitudinally ahead of the EV; they do not represent a negative physical time to collision.
\begin{figure*}[ht]
    \centering
    \includegraphics[width=\linewidth]{Figures/RDRes.jpg}
    \caption{Velocity, acceleration, lateral displacement, and time-to-collision of RD experiments. Subfigure arrangement is the same as Figure \ref{AV2}.}
    \label{RD}
\end{figure*}
\begin{figure*}[ht]
    \centering
    \includegraphics[width=\linewidth]{Figures/HDRes.jpg}
    \caption{Velocity, acceleration, lateral displacement, and time-to-collision of HD experiments. Subfigure arrangement is the same as Figure \ref{AV2}.}
    \label{HD}
\end{figure*}
\begin{figure*}[ht]
    \centering
    \includegraphics[width=\linewidth]{Figures/NURes.jpg}
    \caption{Velocity, acceleration, lateral displacement, and time-to-collision of NU experiments. Subfigure arrangement is the same as Figure \ref{AV2}.}
    \label{NU}
\end{figure*}
\begin{figure*}[ht]
    \centering
    \includegraphics[width=\linewidth]{Figures/NGRes.jpg}
    \caption{Velocity, acceleration, lateral displacement, and time-to-collision of NG experiments. Subfigure arrangement is the same as Figure \ref{AV2}.}
    \label{NG}
\end{figure*}

For all compared methods other than the NN-based approaches, the reference velocity is computed based on TTC. In general, LSTM\_SP and LSTM\_OP achieve the highest speeds across all experiments. However, their high speeds are not always reasonable, especially when the LSTM models, trained on the Argoverse 2 dataset, fail to accurately forecast future motion. This limitation is also evident in Figure \ref{dict}. The maximum velocity in Argoverse 2 is less than $30\mathrm{m/s}$, which is significantly lower than the average velocity in highway scenes, such as those in HighD and NGSIM.

LSTM\_SP and LSTM\_OP generally exhibit lower TTC values among the retained observations. Methods equipped with a contingency plan generally show lower velocities and stronger deceleration. Still, the average velocities of these methods are not substantially lower than the environment velocity, especially in AV2 and NuScenes, where the scenes are more likely to be in-distribution. The velocity distributions provide additional information on the conservatism of the methods and show that the proposed method does not achieve its safety performance simply by continuously stopping the EV.

In terms of acceleration, LSTM\_SP and LSTM\_OP exhibit smoother acceleration profiles, as the other methods tend to execute contingency stops more frequently. Regarding lateral behavior, the proposed method generally results in minimal lateral displacement. This is partially due to the influence of the preference term $p_{i}$, which encourages the vehicle to stay in its current lane. This behavior can be interpreted as a countermeasure to distribution shift, where the EV is discouraged from deviating from the current lane unless such plans are identified as negative or OOD based on the contrastive similarity score and reconstruction loss. When the vehicle does deviate into OOD scenarios, the contingency plan is triggered to guide the EV back into its lane and re-evaluate the traffic situation.

\subsection{Qualitative Results}
\begin{figure*}
    \centering
    \includegraphics[width=\linewidth]{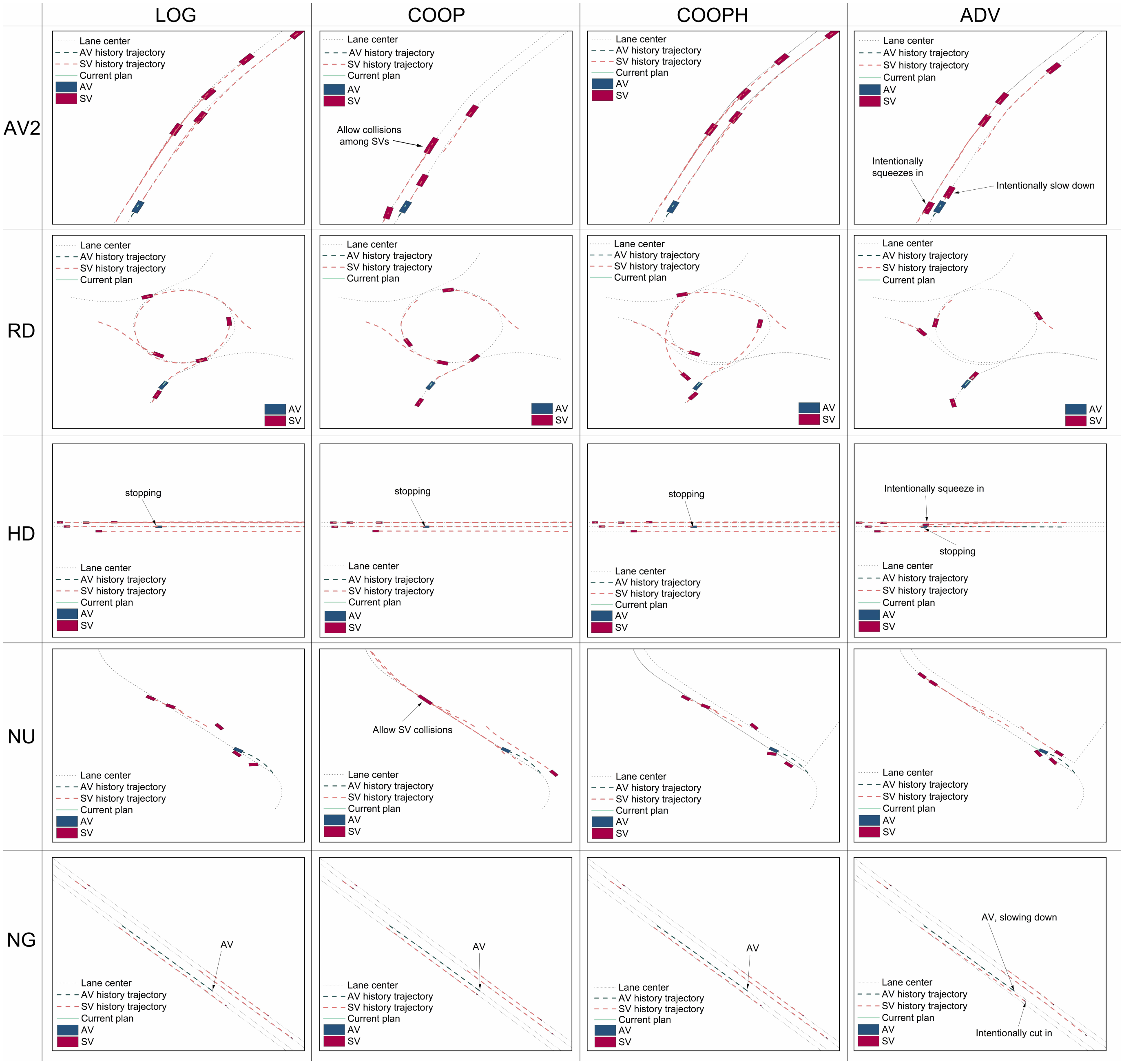}
    \caption{Visualization of the LAPnP0.}
    \label{viz}
\end{figure*}

Due to space limitations and the limited difference between LAPnP variants, we only visualize LAPnP0 in Figure \ref{viz}. By using different SV control algorithms, we comprehensively evaluate the performance of the EV's PnP module. In particular, the ADV environment presents extremely challenging scenarios, serving as pressure tests for the EV. Despite these difficulties, our algorithm safeguards the vehicle by jointly evaluating the contrastive loss and reconstruction loss. The testing scenes, such as those in AV2-COOP, do not guarantee collision-free interactions among SVs, in order to reduce computational cost. SV–SV collisions are not part of the EV outcome metric and are a limitation of the simplified environment. The EV is still expected to handle these failures and abnormal contexts appropriately, since our focus is on assessing worst-case or lower-bound performance rather than behavior in natural or ideal conditions. Although the proposed method improves the overall success rate in many settings, it does not reduce every failure mode. Higher front-collision rates are observed in some LOG and ADV cases, while rear collisions can increase in LOG environments because the replayed SVs do not respond to EV braking. Therefore, the overall success rate should be interpreted together with the individual OT, RC, and FC results reported in Table \ref{allRes}.

\section{Limitations}
The current implementation requires additional GPU memory to store the positive and negative reference representations and to compute cosine similarities during inference. This overhead increases with the number of candidate PnP combinations and stored reference representations.

In our method, we assume that ethically inappropriate or traffic-law-violating behaviors in their extreme form typically result in collisions. Therefore, negative samples are primarily generated based on the relative distance between the EV and SVs using Eqs. (\ref{G21}) - (\ref{D22}). Incorporating more deliberate and nuanced criteria in generating these samples could further improve the quality of training data.

Additionally, the contingency plan included in this work is designed mainly to demonstrate the proposed safeguard mechanism rather than to optimize emergency driving behavior. More flexible contingency actions, such as risk-dependent deceleration or lane-change maneuvers, could be incorporated to improve driving smoothness and reduce unnecessary stopping. The contingency trigger could also be combined with risk estimation to determine the appropriate level of intervention. For instance, in our experiments, when SVs are far from the EV but the context is identified as OOD, the current strategy may still bring the EV to a stop. Incorporating additional risk or distance information could reduce such overly conservative responses.

As discussed earlier, the proposed contrastive loss and reconstruction loss can be used in conjunction with other evaluation metrics to further enhance the safety and robustness of the vehicle.

\section{Conclusion}
We propose a novel prediction and planning framework that addresses the unique challenges of out-of-distribution detection and insufficient exposure to negative samples in self-driving algorithms. Unlike existing methods, the proposed framework bases its prediction and planning decisions on the evaluation of contrastive loss and reconstruction loss. We construct an interaction model and generate counterfactual scenarios using both a Stackelberg-inspired sequential optimization and a diffusion model. The encoder is trained using the anchor and generated counterfactual samples to separate positive and negative PnP representations, while the decoder is trained to reconstruct only the anchor samples from the training dataset. We conduct closed-loop cross-dataset and cross-environment evaluations of the proposed PnP filtering framework, including adversarial testing. The best-performing variant achieves an overall successful-accomplishment rate of 85.3\% in the aggregated evaluation, outperforming the tested baselines. This approach presents a new direction for designing PnP frameworks in safety-critical scenarios.


\ifCLASSOPTIONcaptionsoff
  \newpage
\fi

\appendix
\begin{table}[t]
\centering
\caption{Learned model and inference configuration.}
\label{tab:implementation}
\scriptsize
\setlength{\tabcolsep}{2pt}
\renewcommand{\arraystretch}{1.08}
\begin{tabularx}{\columnwidth}{
    >{\raggedright\arraybackslash}p{0.22\columnwidth}
    >{\raggedright\arraybackslash}p{0.27\columnwidth}
    >{\raggedright\arraybackslash}X}
\toprule
\textbf{Component} & \textbf{Parameter} & \textbf{Setting} \\
\midrule

\multirow{2}{*}{PnP input}
& History
& 10 steps; EV + $L=5$ closest SVs \\
\cmidrule(lr){2-3}
& Missing SVs
& Virtual non-interacting vehicles at relative position $(200,200)$ m \\
\midrule

Prediction
& Future horizon
& 15 steps \\
\midrule

\multirow{2}{*}{Static dictionary}
& Dictionary size
& 100 classes per agent \\
\cmidrule(lr){2-3}
& Candidates
& EV: top $M=3$; each SV: top $O=2$ \\
\midrule

\multirow{4}{*}{Dynamic dictionary}
& EV candidates
& $N=9$ \\
\cmidrule(lr){2-3}
& $d_{\rm ref}$
& $\{-4,0,4\}$ m \\
\cmidrule(lr){2-3}
& $v_{\rm ref}$ candidates
& $0.5\min(\max(1,v_{\rm EV}),v_{\rm ref})$;
$\min(1.1\max(1,v_{\rm EV}),v_{\rm ref})$;
$v_{\rm ref}$.\\
\cmidrule(lr){2-3}
& Horizon
& 3 s \\
\midrule

\multirow{2}{*}{Candidate evaluation}
& Number
& $(M+N)O^L=384$ joint PnP candidates \\
\cmidrule(lr){2-3}
& Processing
& All 384 candidates are processed as one NN batch \\
\midrule

PnP filtering
& Thresholds
& $l_{r,\rm th}=1.5$; $l_{c,\rm th}=0.1$ \\
\midrule

Lane preference
& Selection
& Prefer current lane, as it matches the global plan \\
\midrule

Classifier
& Output
& $6\times100$ logits; per-agent softmax \\
\midrule

Negative samples
& Number
& 8 counterfactual samples per anchor \\
\midrule

\multirow{3}{*}{Diffusion}
& Candidate count
& $K=100$ per agent \\
\cmidrule(lr){2-3}
& Input/output
& 10-step 12-D history; 15-step 12-D future \\
\midrule

\multirow{2}{*}{Diffusion training}
& Noise schedule
& 100 steps; linear $\beta:0.001\rightarrow0.3$ \\
\cmidrule(lr){2-3}
& Optimization
& Adam; LR $10^{-4}$; batch 256; 5000 epochs \\
\midrule

Computation
& Similarity
& GPU-vectorized cosine similarity to stored references \\

\bottomrule
\end{tabularx}
\end{table}
\begin{table}[t]
\centering
\caption{Closed-loop evaluation configuration.}
\label{tab:evaluation_config}
\scriptsize
\setlength{\tabcolsep}{2pt}
\renewcommand{\arraystretch}{1.08}
\begin{tabularx}{\columnwidth}{
    >{\raggedright\arraybackslash}p{0.20\columnwidth}
    >{\raggedright\arraybackslash}p{0.27\columnwidth}
    >{\raggedright\arraybackslash}X}
\toprule
\textbf{Environment} & \textbf{Parameter} & \textbf{Setting} \\
\midrule

\multirow{2}{*}{Common}
& Evaluation
& 10 Hz; 6 s closed-loop horizon \\
\cmidrule(lr){2-3}
& SVs
& Up to 8 SVs in environment control \\
\midrule

LOG
& SV behavior
& Replay recorded trajectories without EV response \\
\midrule

\multirow{6}{*}{COOP}
& Horizon
& 15 steps; 0.2 s/step; 3 s \\
\cmidrule(lr){2-3}
& Vehicle model
& Discrete kinematic model with state $[v,\psi,x,y]$ \\
\cmidrule(lr){2-3}
& Optimizer
& \texttt{fmincon}, SQP \\
\cmidrule(lr){2-3}
& Constraints
& $a\in[-2,2]$ m/s$^2$; $\dot{\psi}\in\pm6^\circ$/s \\
\cmidrule(lr){2-3}
& Interaction field
& $L=9$, $W=2$ \\
\cmidrule(lr){2-3}
& Objective weights
& Tracking: 1; speed: 1; interaction: 100 \\
\midrule

\multirow{2}{*}{COOPH}
& Horizon/model
& Same as COOP \\
\cmidrule(lr){2-3}
& Objective weights
& Reference tracking: 1; interaction: 100 \\
\midrule

\multirow{3}{*}{ADV}
& Horizon/model
& Same as COOP \\
\cmidrule(lr){2-3}
& Interaction field
& $L=9$, $W=2$ \\
\cmidrule(lr){2-3}
& Objective weights
& Tracking: 1; adversarial interaction: 100 \\
\midrule

\multirow{3}{*}{Evaluation}
& Off-target
& More than 5 m from the reference route at 6 s \\
\cmidrule(lr){2-3}
& Collision footprint
& Approx. $4.4\times1.8$ m rectangle \\
\cmidrule(lr){2-3}
& Collision type
& Front/rear determined by longitudinal Frenet ordering \\
\midrule

NN\_MD
& Threshold
& 3000; maximum Mahalanobis distance on the AV2 training split \\
\midrule

NN\_Entropy
& Threshold
& 3; \\
\midrule

LAPnP
& Thresholds
& $l_{r,\rm th}=1.5$; $l_{c,\rm th}=0.1$ \\

\bottomrule
\end{tabularx}
\end{table}

\bibliographystyle{IEEEtran}
\bibliography{LAPnP}
\vspace{-1cm}
\begin{IEEEbiography}[{\includegraphics[width=1in,height=1.25in,clip,keepaspectratio]{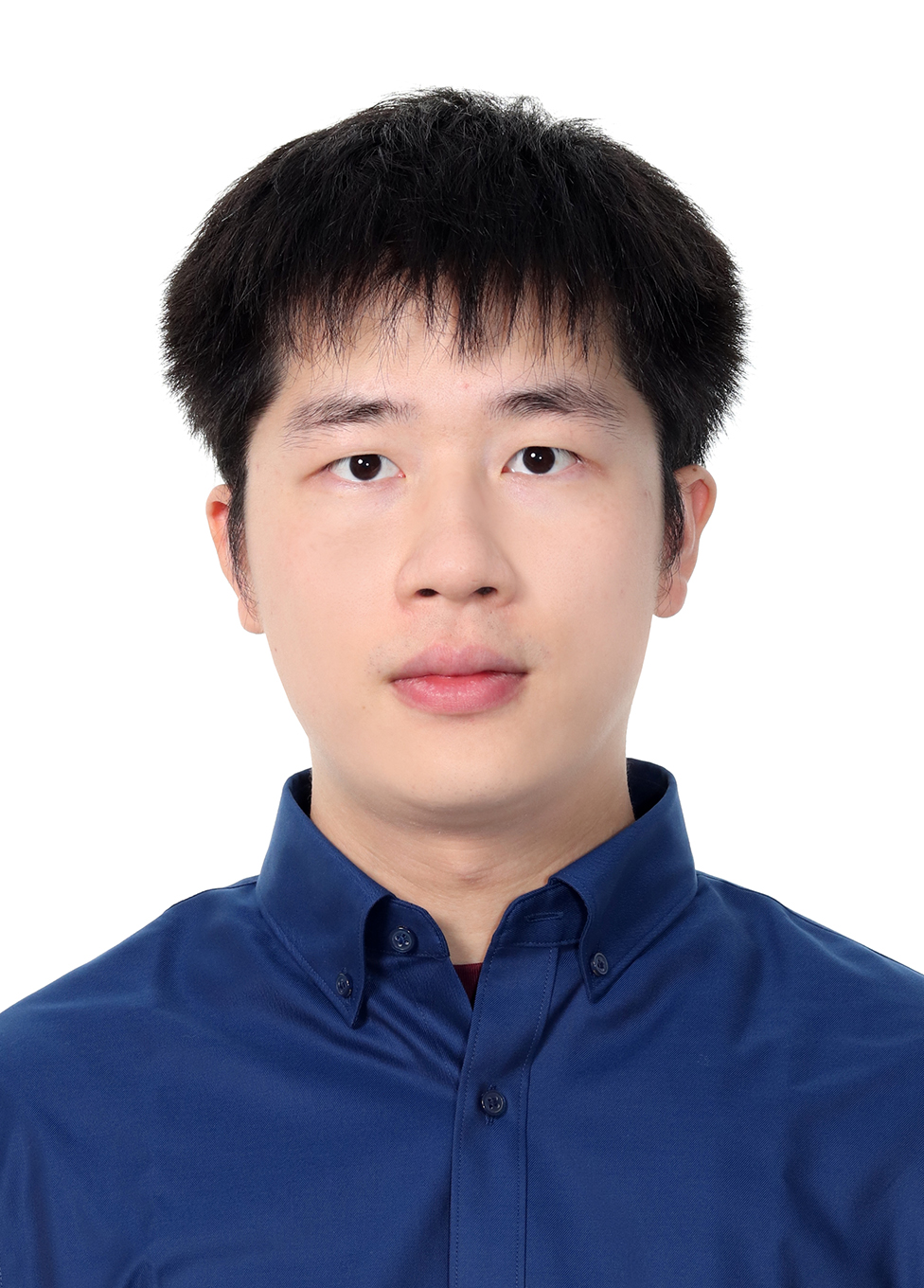}}]{Yiran Zhang} received the B.E. degree in mechanical engineering and the M.E. degree from Hefei University of Technology, Hefei, China, in 2016 and 2019, respectively. He is currently pursuing the Ph.D. degree with the School of Mechanical and Aerospace Engineering, Nanyang Technological University, Singapore. His current research interests include prediction decision-making and human–machine interaction.
\end{IEEEbiography}
\vspace{-1cm}
\begin{IEEEbiography}[{\includegraphics[width=1in,height=1.25in,clip,keepaspectratio]{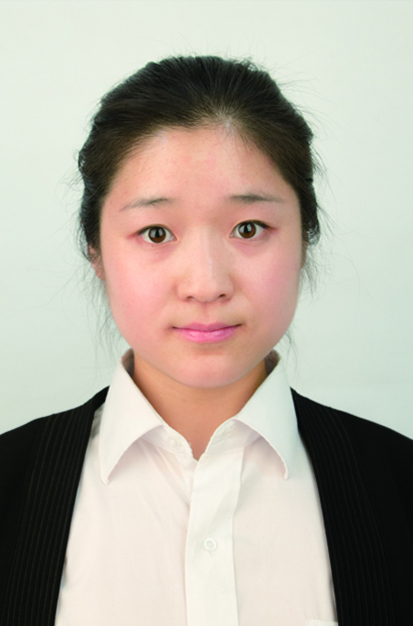}}]{Hui Shi} received the B.Sc. and M.Sc. degrees in mechanical and automatic engineering from the Northeastern University, Shenyang, China, where she is currently pursuing the Ph.D degree with the Department of Mechanical Engineering. She was a joint PhD researcher at the School of Mechanical and Aerospace Engineering,Nanyang Technological University, Singapore, during 2023-2024. Her research interests include sensor fusion, cooperative localization and navigation, and simultaneous localization and mapping. 
\end{IEEEbiography}
\vspace{-1cm}
\begin{IEEEbiography}[{\includegraphics[width=1in,height=1.25in,clip,keepaspectratio]{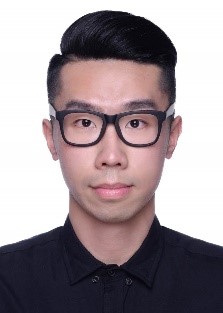}}]{Shanhe Lou} received the Ph.D. degree from the School of Mechanical Engineering, Zhejiang University, Hangzhou, China, in 2020. He is currently a Research Fellow with the Department of Mechanical and Aerospace Engineering, Nanyang Technological University, Singapore. His current research interests include intelligent manufacturing, human-robot collaboration, and human-cyber-physical systems.
\end{IEEEbiography}
\vspace{-1cm}
\begin{IEEEbiography}[{\includegraphics[width=1in,height=1.25in,clip,keepaspectratio]{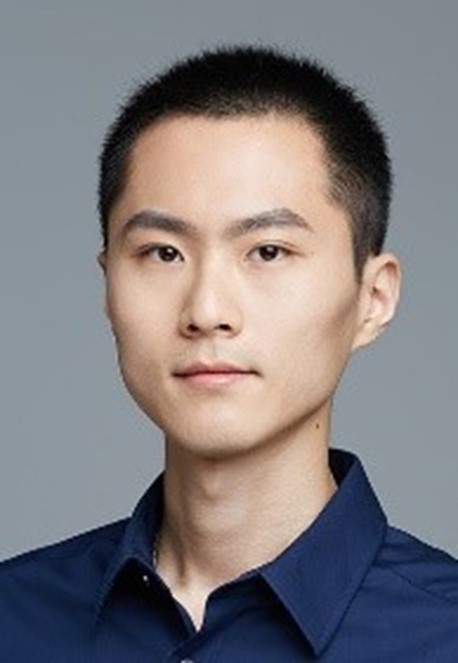}}]{Chen Lv} (Senior Member, IEEE) is a Nanyang Assistant Professor at School of Mechanical and Aerospace Engineering, and the Cluster Director in Future Mobility Solutions, Nanyang Technological University, Singapore. He received his PhD degree at Department of Automotive Engineering, Tsinghua University, China in Jan 2016. He was a joint PhD researcher at UC Berkeley, USA during 2014-2015, and worked as a Research Fellow at Cranfield University, UK during 2016-2018. He joined NTU and founded the Automated Driving and Human-Machine System (AutoMan) Research Lab since June 2018. His research focuses on intelligent vehicles, automated driving, and human-machine systems.
\end{IEEEbiography}
\vfill
\end{document}